\PassOptionsToPackage{table}{xcolor}
\documentclass[10pt]{article}
\usepackage[preprint]{tmlr}
\usepackage{amsmath,amssymb,amsthm,graphicx,booktabs,longtable,array,tabularx,multirow}
\usepackage{flafter}
\usepackage[section]{placeins}

\usepackage{xcolor}
\definecolor{ReferenceBlue}{HTML}{36566F}
\definecolor{CitationBrown}{HTML}{7A542F}
\definecolor{KeyRowTint}{HTML}{EEE5D8}
\usepackage{hyperref}
\usepackage{url}
\hypersetup{colorlinks=true,linkcolor=ReferenceBlue,citecolor=CitationBrown,urlcolor=ReferenceBlue,pdfauthor={Ji Dai, Jiayi Li, Zihan Zhou, Quan Fang},pdftitle={Can Representation Diagnostics Guide Further Training?}}
\title{Can Representation Diagnostics\\Guide Further Training?}
\author{\name Ji Dai\textsuperscript{1} \quad Jiayi Li\textsuperscript{1} \quad Zihan Zhou\textsuperscript{2} \quad Quan Fang\textsuperscript{1} \\
\addr \textsuperscript{1}Beijing University of Posts and Telecommunications \\
\addr \textsuperscript{2}Shanghai Jiao Tong University}
\begin{document}
\maketitle
\raggedbottom
\begingroup
\renewcommand{\thefootnote}{}
\footnotetext{Large language models assisted with manuscript drafting, mathematical exposition and figure-code preparation.}
\endgroup
\begin{abstract}
Improving a trained model involves choosing which components to update and whether to change the training objective. Probes can estimate task variables from learned representations, but whether such diagnostics can inform these choices remains unclear. We compare alternative training procedures from the same checkpoints under specified budgets. In physical prediction, models with similar initial prediction errors and linear probe scores for the drag coefficient respond differently to an additional loss that encourages representations of histories from the same system to agree. At matched update counts, this loss reduces mean prediction error by 65.4\% relative to continuation without it in models pretrained to align incorrectly paired histories from different systems. Models pretrained to align histories within a single rollout gain little from the loss. The large gain is absent under another training configuration despite low initial linear probe scores. During encoder updates in mismatched models, drag becomes easier to decode while prediction error temporarily rises. In within-rollout models, training the predictor alone improves prediction with the representation fixed. In offline control, decoded task directions support higher returns through separately trained reference policies, while adaptation gains for the original policies vary across training procedures and budgets. In physical prediction and in-context regression, adding diagnostic features to selectors using task performance, reference information and training progress does not reliably improve procedure selection. Diagnostics for further training should be judged by the outcomes they predict and the decisions they improve.
\end{abstract}
\noindent\makebox[\linewidth][c]{\href{https://dual-adaptation-review.mintyeft32768.chatgpt.site/}{\textbf{Code \& numerical materials}}.}\par
\section{Introduction}
A model's current prediction error measures its performance but does not by itself specify which training procedure to use. Consider a physical prediction model in which an encoder summarizes past interactions and a predictor uses this representation to forecast motion. A probe can test whether drag, a property of the underlying system, can be decoded from the representation. Weak readout might suggest improving the encoder, whereas accurate readout with poor prediction might suggest keeping the representation fixed and training the predictor. Can measurements of the current model help choose between such procedures?

Probing studies examine what information can be decoded and how the probe itself affects the measurement \citep{controltasks,probingreview}. Decodable information need not contribute to model behavior \citep{taskrelevance}, and accurate task-variable recovery can coexist with poor prediction \citep{latenticl}. LogME and RankMe assess pretrained representations in relation to transferability and downstream performance \citep{logme,rankme}. Predicting a model's response to further optimization asks a different question. Updating the encoder can change the features on which the predictor relies, and fine-tuning can distort useful pretrained features \citep{featuredistortion}. Improved readout need not immediately translate into better prediction. Even when linear readout is weak, training the predictor alone may improve performance. Anticipating these responses could help avoid the cost of evaluating every candidate training procedure.

\begin{figure}[!htbp]
\centering\includegraphics[width=\linewidth]{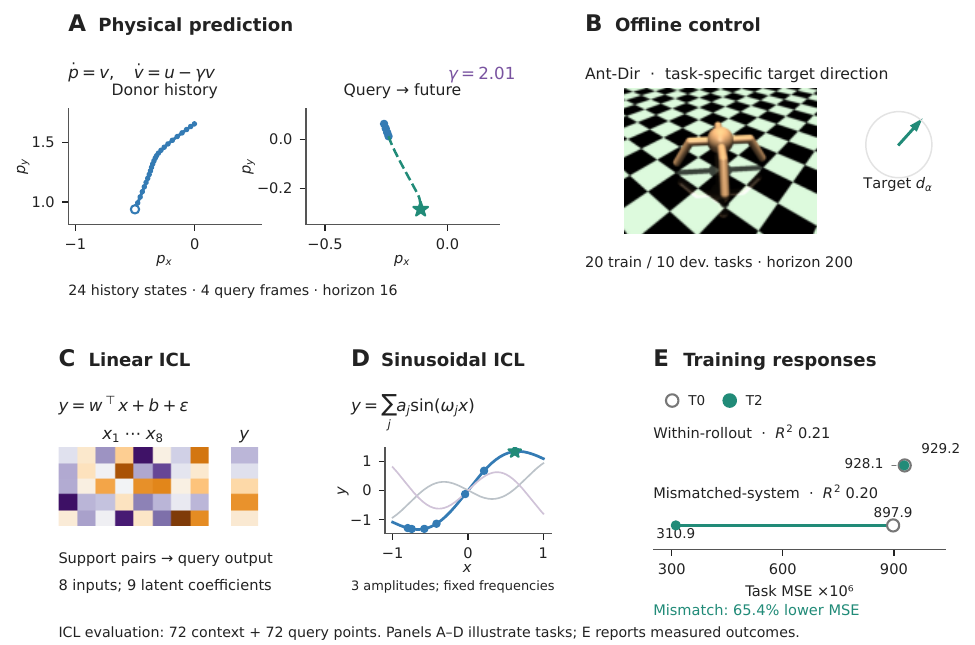}
\caption{Task settings and a representative adaptation contrast. (A) A planar damped-force system: a donor history informs prediction of a query rollout's future state. Solid segments are observed positions; the dashed segment and star show the simulated future. (B) Ant morphology rendered in MuJoCo, alongside a schematic task direction. (C) Five support pairs from eight-dimensional linear regression with an intercept; input and output colors span $[-2,2]$ and $[-6,6]$, respectively. (D) Three sinusoidal tasks with fixed frequencies; dots denote support samples and the star a query. Panels A, C and D are generated task examples; B is a static environment illustration. (E) Recorded family-mean physical-prediction errors under native continuation (T0) and added alignment (T2), accompanied by initial linear readout scores. The 65.4\% reduction concerns the mismatched-system family. Figure~\ref{fig:world-endpoints} reports individual models and uncertainty.}
\label{fig:tasks}
\end{figure}

We apply alternative procedures to copies of the same checkpoint and relate their outcomes to measurements taken before training. We measure whether task variables can be decoded (\emph{formation}), how outputs respond to context substitutions at a fixed query (\emph{usage}), and what performance the available information supports relative to task-blind controls and separately trained references (\emph{value}). We refer to these aspects as FUV. Two questions guide the study: do similar initial readout and task performance imply similar training responses, and do additional diagnostics improve procedure selection beyond task performance, reference information and training progress? Physical prediction provides controlled pretraining comparisons and training trajectories; offline control examines policy adaptation; in-context learning (ICL) on regression tasks, where input--output examples guide prediction for a new input, extends the selection study (Figure~\ref{fig:tasks}).

Models with similar initial measurements can respond very differently to the same additional training objective. To examine how pretraining affects the response to added alignment, we compare models pretrained to align histories from one rollout (within-rollout) with models pretrained to align deliberately mismatched histories from different systems (mismatched-system). Both yield linear probe $R^2$ scores near 0.2 for drag and similar prediction errors, so readout alone provides little basis for choosing different procedures. Adding a same-system alignment loss to the original objective reduces mean error by 65.4\% in mismatched models relative to continuation without the added loss at matched update counts, but offers little additional benefit in within-rollout models. During encoder updates, mismatched-model readout improves while prediction error temporarily rises; subsequent predictor training lowers error. Within-rollout models improve prediction with nearly unchanged readout, including through predictor-only training. Readout and prediction performance can thus improve at different stages.

Alignment gains also vary across pretraining and continuation settings. In a separate collection pretrained without mismatched pairs, ten within-rollout models again show little extra benefit. Ten native-split models pretrained without an alignment loss start with high linear readout; eight finish with higher error under added alignment than under native continuation. Under a configuration with different data, loss coefficients and continuation implementation, mismatched models again exhibit low linear readout but lack the large alignment gain. Initial readout alone therefore does not determine whether this additional objective will improve prediction.

Useful task information raises a further question: how can training translate it into gains for the original model? In Ant-Dir, a simulated quadruped moves toward a target direction; its policy receives encoded task interactions rather than the direction itself. We train reference policies on true directions and evaluate them with directions decoded from the original representations; they outperform the original policies in all four families. Allowing encoder updates helps models with a previously frozen random encoder at matched update counts. Training a freshly initialized actor--critic improves end-to-end models with the encoder fixed, using five times the update budget of the shorter continuation procedures.

To test whether diagnostics improve training decisions, we predict the gains of alternative training procedures from measurements taken before training. Adding diagnostics to task performance, reference information and training progress does not reliably improve choices on held-out source trajectories in physical prediction and ICL. Individualized selection can improve on the best fixed procedure only when no single procedure is optimal across models. Realizing this advantage through diagnostics requires predicting differences in relative training gains. We therefore also examine individualized choices based directly on observed training outcomes. In physical prediction with a single query frame, supplying the true drag coefficient reduces prediction error by 99.9\% relative to a no-history reference. Despite the substantial value of this information, choosing a procedure for each model on one set of systems offers no reliable advantage over a common procedure when evaluated on other systems.

\paragraph{Contributions.}
\begin{itemize}
\item \textbf{Training responses beyond initial readout.} Models with similar initial linear probe scores and prediction errors can respond differently to the same additional training objective. Readout and prediction performance can improve at different stages of training.
\item \textbf{Information value and adaptation gains.} Decoded task information supports higher returns through separately trained reference policies, while gains from adapting the original models vary with the update procedure and training budget.
\item \textbf{Diagnostics for training decisions.} Additional diagnostic features do not reliably improve procedure selection beyond a baseline using task performance, reference information and training progress in the studied settings. Individualized choices based on observed outcomes also show no reliable advantage over a common procedure in one-frame physical prediction.
\end{itemize}

\section{Related work}
Probing distinguishes recoverable information from its contribution to behavior. Control tasks reveal probe memorization \citep{controltasks}, minimum-description-length probes account for extraction effort \citep{mdlprobe}, and amnesic probing tests behavior after removing information \citep{amnesic}. Reviews and task-relevance experiments caution against interpreting readout accuracy as use \citep{probingreview,taskrelevance}. Our closest ICL precedent is \citet{latenticl}, whose explicit latent-bottleneck experiments show that recovering task variables need not ensure robust downstream prediction. Our ICL implementation builds on their released code.

Transferability and representation-quality measures provide related assessments. LogME uses label evidence \citep{logme}; RankMe uses effective rank \citep{rankme}. Our decision problem is to choose among further-training procedures from a given checkpoint and assess whether diagnostics help anticipate their outcomes. Fine-tuning can distort pretrained features under distribution shift \citep{featuredistortion}, and optimization depends on parameterization \citep{naturalgradient}. Adaptive fine-tuning also chooses what to update: SpotTune learns instance-dependent routing between pretrained and fine-tuned layers \citep{spottune}, while AutoFreeze adapts which layers are trained to reduce fine-tuning cost \citep{autofreeze}.

The physical-prediction experiments also connect to counterfactual dynamics \citep{cophy} and predictive representation learning \citep{ijepa,vjepa}. Their source objectives use variance/covariance regularization and SIGReg \citep{vicreg,lejepa}. A companion study \citep{sprii_companion} investigates relation-based pretraining of persistent representations through alignment and cross-context prediction. The studies share the controlled dynamics family, source objectives and diagnostic concepts. The present empirical contribution concerns paired adaptation outcomes, conditions affecting alignment gains, and the value of diagnostics for selecting a procedure.

Context-based meta-RL explicitly separates task inference from control. PEARL combines probabilistic context inference with off-policy learning \citep{pearl}. FOCAL, CORRO and UNICORN develop context objectives for offline meta-RL \citep{focal,corro,unicorn}. Their objectives motivate our controlled variants with a shared SAC/CQL backend \citep{sac,cql}.

\section{Methods}
\label{sec:framework}
\subsection{Problem formulation}
We consider models that use past observations or examples to predict outputs or select actions. Let $h$ denote this context, $x$ the current query or observation, and $\theta$ a task variable, such as drag or target direction. An encoder produces $z=e_\phi(h)$, which a downstream module $c_\psi(x,z)$ uses for the task. This module is a predictor in regression and an actor--critic in control. We compare procedures that update different components or use different training objectives.

\subsection{Representation diagnostics (FUV)}
\paragraph{Formation (decodability).}
Formation asks whether task factors can be recovered from the representation. We use decodability for this property and linear readout for its measurement with a linear probe. Endpoint comparisons report raw probe $R^2$; regression training trajectories report reference-normalized linear $\widetilde F$. Nonlinear probes provide additional comparisons in Appendix~\ref{app:w1-probes}.
\paragraph{Usage (context dependence).}
Usage asks how the model's prediction or action depends on context. Substituting $h$ at a fixed query measures output sensitivity; comparisons with counterfactual targets or task-informed actions assess whether the change follows the task.
\paragraph{Value (task performance).}
Value asks what task performance the information supports. We compare the context model, a no-context control and a separately trained reference receiving true or probe-decoded factors. The reference supplies an empirical comparison through its specified input interface, not a ceiling on the original model's adaptation. Appendix~\ref{app:diagnostics} gives the setting-specific measurements and normalizations.

\subsection{Paired training procedures}
\begin{figure}[!htbp]
\centering\includegraphics[width=\linewidth]{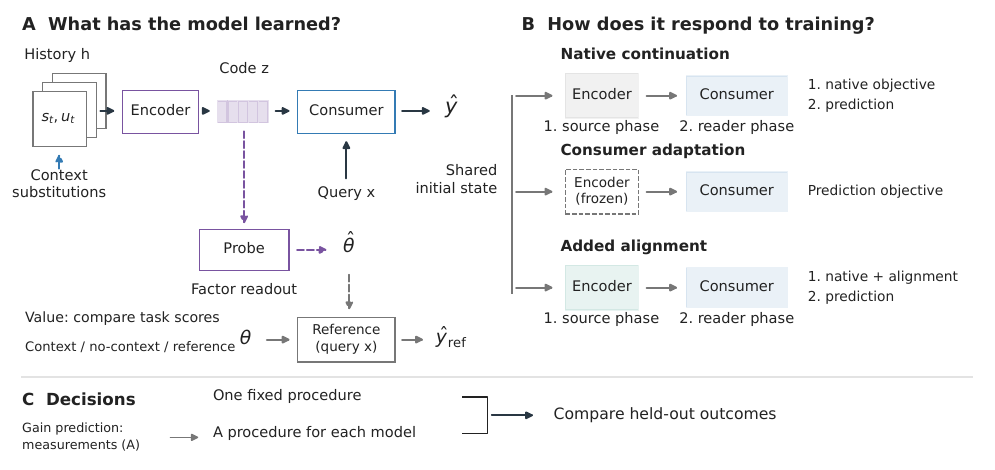}
\caption{From current-model measurements to training decisions. (A) A physical history/query interface illustrates factor readout (formation) and context substitutions (usage); task-informed references provide a separate performance comparison (value). (B) Paired copies share the initial model and applicable optimizer state before receiving specified training procedures. In panel B, filled modules are updated and the dashed encoder is frozen. In physical prediction, native continuation and added alignment first update the source model on their respective objectives and then train the reader on prediction. (C) A fixed procedure and a procedure chosen for each model are compared on held-out outcomes. Measurements before continuation supply features for diagnostic-guided choices; the outcome-based study instead selects from observed training results. Budgets are procedure-specific.}
\label{fig:design}
\end{figure}

For each trained model, we compare procedures from the same checkpoint, sharing initialization, applicable optimizer states and data streams as specified by the protocol. Procedures differ in the parameters updated and the training objectives. In physical prediction, native continuation retains the original objective, predictor-only training freezes the representation, and added alignment encourages same-system histories to have similar codes (Figure~\ref{fig:design}). Native continuation and added alignment update the source model before training its prediction head, termed the reader. Treatment labels are local to each setting; Section~\ref{sec:design} gives the actual procedures and budgets.

\subsection{Adaptation gains and procedure selection}

Let $S$ be a larger-is-better task score, with $S=-E$ for regression error $E$. For starting model $i$ and training procedure $t$, define
\begin{equation}
 g_i(t)=S_i^{\rm after}(t)-S_i^{\rm before}.
 \label{eq:gain}
\end{equation}
\begin{samepage}
The procedure specifies the trainable parameters, objective, optimizer and budget. Paired differences $g_i(t)-g_i(t')$ compare two procedures from the same model. A selector $\pi$ chooses one procedure from its allowed information; its regret is $\max_t g_i(t)-g_i(\pi(i))$. The selector studies also use reference-normalized gains $G_i(t)$, defined in Appendix~\ref{app:diagnostics}. We report raw task error alongside normalized regret. The observed best treatment supplies a hindsight comparator over the evaluated procedures.\par
\end{samepage}

\paragraph{Conditions for individualized adaptation.}
Let $\mu_i(t)=\mathbb E[g_i(t)]$ denote the expected gain for a finite treatment set. The population advantage of an ideal model-specific choice over the best fixed treatment is
\begin{equation}
 \mathcal H=\mathbb E_i[\max_t \mu_i(t)]-\max_t\mathbb E_i[\mu_i(t)]\geq0.
 \label{eq:selection-value}
\end{equation}
If $\mu_i(t)=a_i+b_t$, all models share a best treatment and $\mathcal H=0$, regardless of a separately measured task-informed reference advantage. A learned selector also needs to predict variation in treatment preferences. Its measured advantage on held-out outcomes can be negative; $\mathcal H$ describes the ideal choice from expected gains.

\section{Experimental setup}
\label{sec:design}
\subsection{Tasks and models}
Physical prediction supplies controlled comparisons and training trajectories; offline control examines policy adaptation; in-context regression extends the procedure-selection study to function learning. Table~\ref{tab:scope} summarizes their information interfaces.

\begin{table}[!htbp]
\centering\small
\caption{Tasks and information interfaces. Source families and treatment labels are setting-specific.}
\label{tab:scope}
\begin{tabularx}{\linewidth}{l l l X}
\toprule
\textbf{\boldmath Setting} & \textbf{\boldmath Context} & \textbf{\boldmath Task factor} & \textbf{\boldmath Task output}\\
\midrule
Physical prediction (W1) & Interaction history & Drag & Predict a future state\\
Ant-Dir & Task transitions & Target direction & Select a control action\\
Linear ICL & Support examples & Linear coefficients & Predict a query output\\
Sinusoidal ICL & Support examples & Sine coefficients & Predict a query output\\
\bottomrule
\end{tabularx}
\end{table}

\paragraph{Physical prediction.}
W1 is a planar damped-force system with a fixed scalar drag. A history encoder learns to predict future latents from observed states and controls. Its split representation separates persistent and transient coordinates; a downstream reader uses the persistent code, a four-frame query and known future controls to predict the state sixteen steps ahead. Pretraining variants differ in how histories are paired for persistent-code alignment, as detailed in Appendix~\ref{app:training}. All comparisons use disjoint diagnostic and effect systems from the development collection (Appendix~\ref{app:environments}).

\paragraph{Offline control.}
In Ant-Dir, an encoder aggregates task transitions and its code conditions an actor--critic that controls a quadruped's direction of motion. We compare FOCAL-style, UNICORN-style, end-to-end and frozen-random models, with three seeds each and a shared SAC/CQL backend. A probe decodes target direction for a separately trained, task-informed reference policy. Ant was selected after the Hopper reference comparison in Appendix~\ref{app:additional}.

\paragraph{In-context regression.}
A context Transformer encodes input--output examples and a prediction Transformer estimates a new query's output. Linear tasks use eight-dimensional inputs with an intercept; sinusoidal tasks combine three fixed-frequency components. Five linear objectives and two sinusoidal sampling rules each use three source seeds. Two checkpoints per trajectory supply thirty linear and twelve sinusoidal evaluated models. Appendix~\ref{app:training} gives architectures and source objectives.

\subsection{Training and evaluation protocol}
\paragraph{Procedures and budgets.}
T0 retains the native objective and T1 freezes the representation while training its downstream module. In W1, T2 adds history alignment during 4,000 source updates followed by 2,000 reader updates. T0 matches these counts; T1 uses only the reader phase. All ICL procedures use 1,400 updates, with T2 adding same-function alignment. Ant compares continued or reinitialized actor--critics and critic-gradient encoder adaptation: native, actor--critic-only and encoder adaptation use 40,000 updates; a fresh actor--critic uses 200,000. Equal update counts do not imply equal computation because alignment adds an auxiliary loss. Table~\ref{tab:ant-treatments} specifies the Ant gradient paths.

\paragraph{Data and evaluation.}
The controlled W1 and ICL studies separate probe fitting, calibration, diagnostic evaluation and treatment outcomes. The ten-seed and five-seed W1 studies fit probes on calibration systems and report readout on separate diagnostic systems. Feature-based selectors hold out whole source trajectories and compare against baselines with the same performance and reference information. The one-frame W1 study instead selects procedures on one fold of system-level outcomes and evaluates them on the other. Feature ranks use the initial-model collection, including held-out features without outcomes; imputation and fitting remain inside training folds. Appendices~\ref{app:diagnostics} and~\ref{app:selection} specify preprocessing and folds.

\paragraph{Statistical units and scope.}
Independent source models are the training replications; continuation repeats and evaluation samples characterize each source. Intervals preserve the specified source, reference and evaluation grouping. The studies use development outcomes, with selection and post-hoc analyses identified alongside their results. Sample sizes appear with each experiment; Appendix~\ref{app:diagnostics} collects the uncertainty conventions.

\section{Results}
\begin{figure}[!p]
\centering\includegraphics[width=\linewidth]{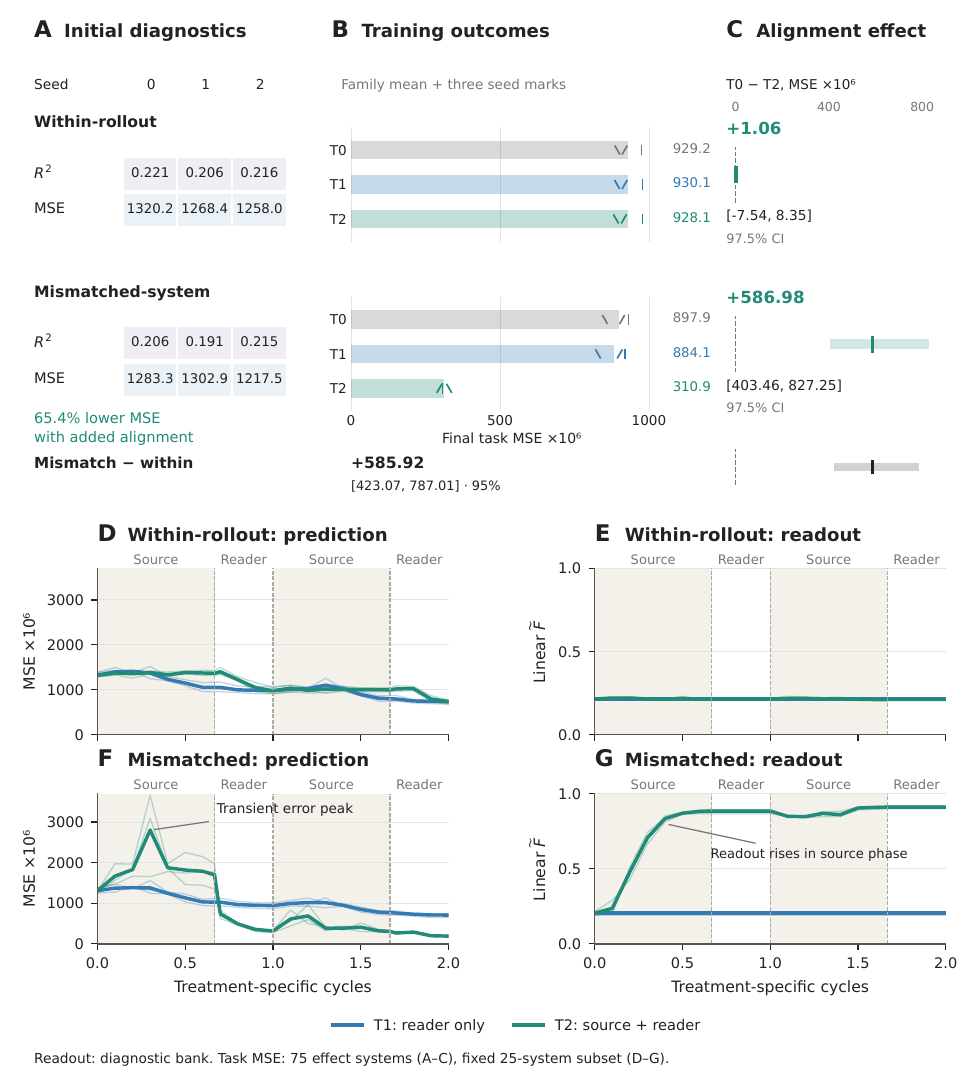}
\caption{Initial diagnostics, paired responses and training dynamics in W1. (A) Initial linear $R^2$ and task MSE for all six models. (B) Family means (bars and labels) and all source endpoints (vertical, forward-slanted and backward-slanted marks for seeds 0, 1 and 2). Each endpoint averages three continuation repeats from the same initial model. (C) Family T0-minus-T2 effects with 97.5\% intervals and their directly tested difference with a 95\% interval; bands show intervals and strokes mark means. Readout uses 75 diagnostic systems; A--C task errors use 75 disjoint effect systems. (D--G) Task error and reference-normalized linear $\widetilde F$ during two training cycles, with within-rollout models above mismatched-system models. Thick lines are means; faint lines retain every trajectory. Shading marks T2 source updates. T1 uses 2,000 reader updates per cycle; T2 uses 4,000 source and 2,000 reader updates. Trajectory errors use a fixed 25-system subset of the effect bank; readout uses the diagnostic bank.}
\label{fig:world-endpoints}\label{fig:world-trajectories}
\end{figure}

\begin{samepage}
\subsection{Similar readout, different training responses}\label{sec:world-results}
\label{sec:controlled-world}
Within-rollout and mismatched-system pretraining yield similar initial linear readout and prediction error, yet sharply different gains from added alignment. Within-rollout pretraining pairs nonoverlapping windows of one rollout; mismatched-system pretraining pairs histories through a fixed incorrect system relation. The source objectives are shared with the companion study \citep{sprii_companion}. Each family has three independently trained models. Their initial linear $R^2$ values cluster around 0.21 and 0.20, respectively, and mean task errors are $1282.2\times10^{-6}$ and $1267.9\times10^{-6}$ (Figure~\ref{fig:world-endpoints}A).\par
\end{samepage}

From each initial model, T0 continues the native source objective and T2 adds correct same-system history alignment. Both use 4,000 source updates followed by 2,000 reader updates; three continuation repeats are averaged within each source. Mismatched-system error falls by 65.4\% under T2 relative to T0, while within-rollout models gain little from the same addition. The directly tested difference between family effects is $585.9\times10^{-6}$ (95\% interval $[423.1,\,787.0]\times10^{-6}$). Figure~\ref{fig:world-endpoints}B--C reports every endpoint and effect interval.

\subsection{Readout and prediction during training}\label{sec:training-dynamics}
During T2's source updates, mismatched-system representations become easier to decode while prediction error rises (Figure~\ref{fig:world-trajectories}F--G). The reader phase then lowers prediction error after the readout improvement has occurred. Within-rollout models show the complementary pattern: prediction improves with nearly unchanged readout, including when only the reader is trained (D--E). These trajectories reveal changes that initial scores and final errors alone do not capture.\par

On the full bank of 75 effect-evaluation systems, T1-minus-T2 benefits for mismatched-system sources remain positive after one and two training cycles and with additional continuation repeats; within-rollout effects remain small. Each T1 cycle comprises 2,000 reader updates; each T2 cycle comprises 4,000 source updates followed by 2,000 reader updates. Fixed MLP and $k$NN probes recover more information than the linear probe in both families, without establishing a between-family difference in the nonlinear increments. Appendices~\ref{app:w1-probes} and~\ref{app:budget-protocol} give these comparisons and all individual trajectories.

\subsection{Effects of pretraining and training configuration}\label{sec:pretraining-effects}
\paragraph{Pretraining without mismatched pairs.}
Low initial linear readout does not guarantee a benefit from added alignment, and high readout can coexist with an alignment cost. We compare ten within-rollout and ten native-split models, each pretrained for 20,000 updates. Native split uses the native prediction objective with same-system history sampling; neither family uses incorrect history pairs. This collection shares a corpus and continuation implementation with the configuration study below. Paired T0/T2 continuations again use 4,000 source and 2,000 reader updates.

\begin{figure}[!htbp]\centering
\includegraphics[width=\linewidth]{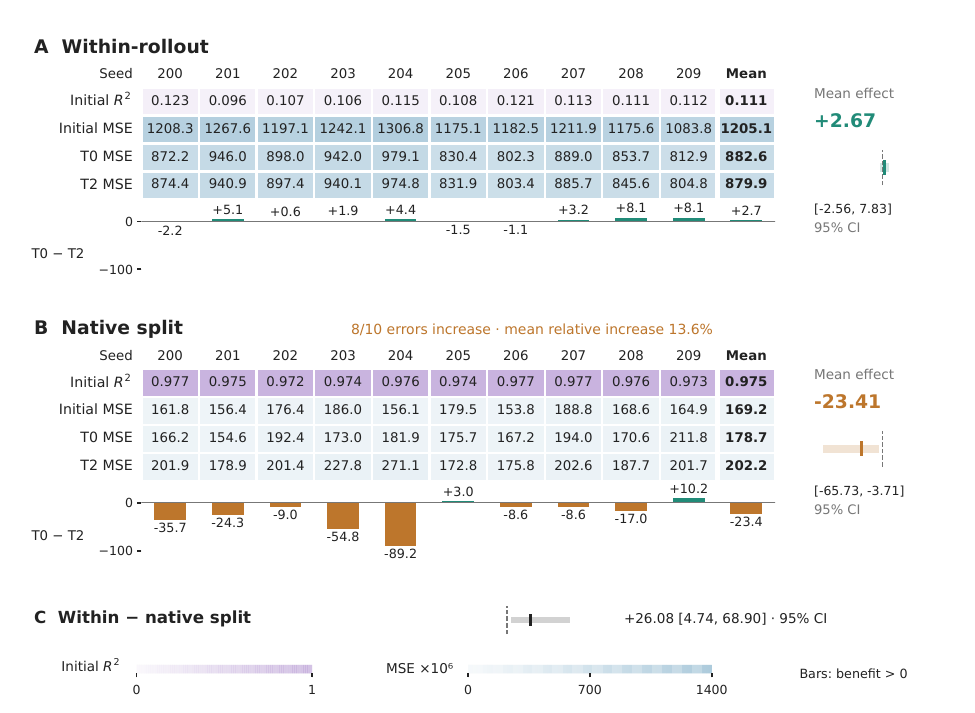}
\caption{W1 models pretrained without mismatched pairs, at equal 20,000-update source budgets. Columns show all ten seeds and family means for (A) within-rollout and (B) native-split models. Matrices retain initial readout, initial error and both paired T0/T2 endpoints. Readout colors share a 0--1 scale; all error cells share an absolute MSE scale. Signed bars below each matrix show T0-minus-T2 effects, where positive values favor alignment. MSEs and effects are in $10^{-6}$ units. Adjacent bands show family effects and 95\% intervals; (C) gives their directly tested difference. All intervals use paired source--system resampling. The 13.6\% annotation averages source-relative error increases over T0; exact endpoints appear in Table~\ref{tab:natural-sources}.}
\label{fig:world-natural}\end{figure}

Native-split models begin with mean linear $R^2=0.975$, versus 0.111 for within-rollout. Added alignment raises native-split error in eight of ten models, with a mean source-relative increase of 13.6\% over native continuation (95\% interval $[2.5\%,\,37.2\%]$). The low-readout within-rollout models show little extra benefit from alignment. Figure~\ref{fig:world-natural} retains all initial diagnostics, errors and paired effects; Appendix~\ref{app:natural-w1} gives the protocol.

\begin{samepage}
\paragraph{Sensitivity to training configuration.}
\label{sec:configuration}
We next ask whether the large alignment response is a stable property of mismatched-system pretraining. A separate configuration trains five sources in each of the within-rollout, native-split and mismatched families. Native split uses 5,000 source updates and the other families 20,000; data, source-loss coefficients and reader/continuation implementation also differ from the controlled comparison.\par
\end{samepage}

Under the alternative training configuration, added alignment increases error in all five mismatched-system models. Their mean T0-minus-T2 effect is $-18.08\times10^{-6}$ (95\% interval $[-50.46,\,11.87]\times10^{-6}$). \par
Both T0 and T2 improve prediction from the initial models, but the large extra benefit of alignment in Section~\ref{sec:controlled-world} is absent here. The same pretraining family thus exhibits different alignment responses across configurations. Several settings change together, so this comparison does not isolate their individual effects. Appendix~\ref{app:independent-w1} reports all source outcomes.\par

\FloatBarrier

\subsection{Decoded information and policy adaptation}\label{sec:ant-adaptation}
\begin{figure}[!htbp]
\centering\includegraphics[width=\linewidth]{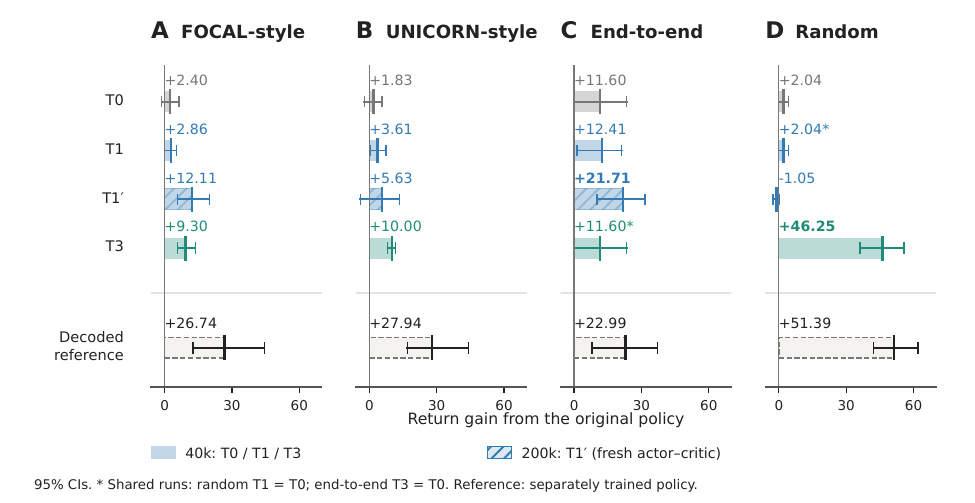}
\caption{Ant-Dir training responses and reference utility. (A--D) The four model families share a return-gain scale. Upper rows show all adaptation gains; the separated lower row shows decoded-reference advantages. Bars end at the estimates and whiskers retain the uncertainty intervals. Adaptation intervals resample three source seeds; reference intervals cross source and reference seeds, with tasks and resets fixed. All intervals are 95\%. Hatched T1$'$ bars use 200,000 updates; solid adaptation bars use 40,000. Asterisks identify shared runs: random T1=T0 and end-to-end T3=T0.}
\label{fig:ant-adaptation}
\end{figure}

Decoded task information can support better control, while improving the original policy requires choosing how to train it.
\paragraph{Performance with decoded task information.}
Across all four model families, the reference policy conditioned on decoded task directions achieves higher returns than the original context policy, with mean advantages of 22.99--51.39 and positive 95\% intervals (Figure~\ref{fig:ant-adaptation}, reference row).

\paragraph{Adapting the original policy.}
Reinitializing and training the end-to-end model's actor--critic for 200,000 updates yields a return gain of 21.71 (95\% interval $[10.14,\,31.62]$). In the frozen-random family, 40,000 updates with critic gradients into the encoder yield a gain of 46.25. The matched 40,000-update contrast against actor--critic-only continuation is 44.21 ($[34.83,\,52.02]$). Encoder adaptation also outperforms actor--critic-only continuation in FOCAL-style and UNICORN-style.

\begin{table}[!htbp]\centering\small
\caption{Ant adaptation procedures. T0 follows the source-specific encoder mask; T3 retains applicable auxiliary objectives while allowing critic gradients into the encoder.}
\label{tab:ant-treatments}
\begin{tabular}{llll}
\toprule
\textbf{\boldmath Procedure} & \textbf{\boldmath Representation} & \textbf{\boldmath Actor--critic} & \textbf{\boldmath Updates}\\
\midrule
T0: native & Native training rule & Continued & 40k\\
T1: actor--critic & Frozen & Continued & 40k\\
T1$'$: fresh actor--critic & Frozen & Reinitialized & 200k\\
T3: encoder adaptation & Critic gradients allowed & Continued & 40k\\
\bottomrule\end{tabular}
\end{table}

The reference policy is trained with clean task descriptors through a different input interface, so its advantage over the original policy is an empirical comparison, not an adaptation ceiling. The fresh actor--critic also receives five times the continuation budget. Appendix~\ref{app:ant-results} reports reference-gap recovery criteria, motion and cost results; Appendix~\ref{app:strength-ant} gives a function-preserving coordinate-conditioning comparison.
\FloatBarrier

\subsection{Diagnostic-guided procedure selection}\label{sec:selection}
We test whether diagnostic measurements improve the choice among candidate training procedures. Ridge gain predictors estimate procedure-specific normalized gains in linear ICL, sinusoidal ICL and four-frame W1. The studies use fifteen, six and eighteen independent source trajectories, respectively; the ICL studies evaluate two checkpoints per trajectory. Outer folds hold out entire trajectories and inner validation selects regularization. The \emph{Performance/reference} baseline receives task scores, reference information and training progress. \emph{Baseline + diagnostics} adds factor readout, context dependence and decoded-reference value. Appendix~\ref{app:selection} gives the full feature sets and evaluation protocol.

\begin{figure}[!htbp]
\centering\includegraphics[width=\linewidth]{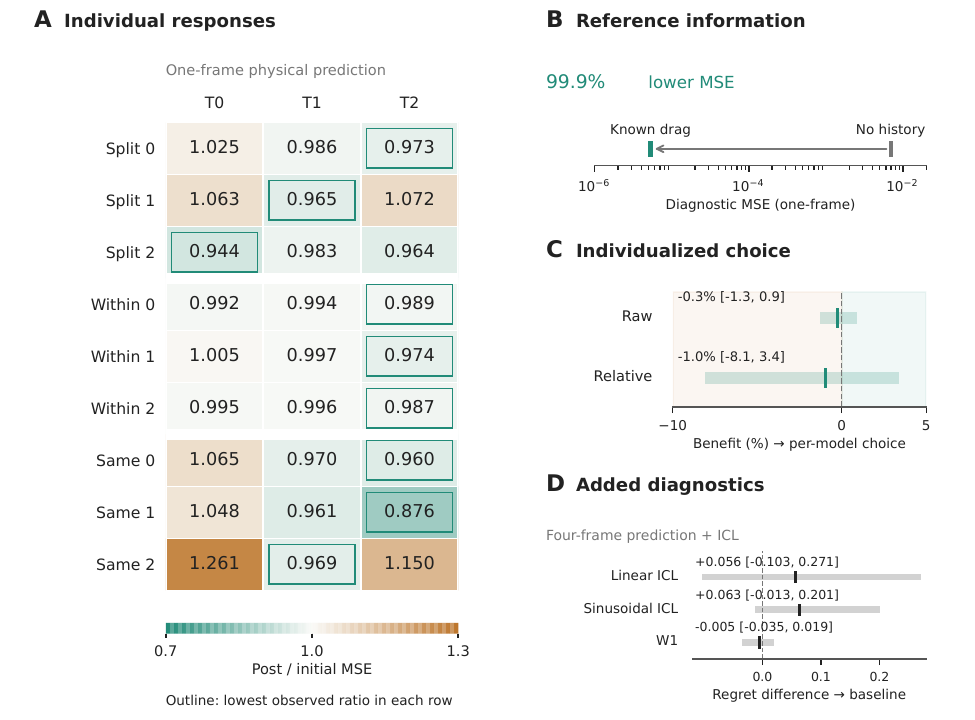}
\caption{Information value and training choice. (A) All 27 one-frame W1 post-treatment/initial MSE ratios. Split, Within and Same denote native-split, within-rollout and same-system sources; suffixes identify source seeds. Color is centered at one. Outlines mark descriptive row minima on the full bank. (B) On the one-frame diagnostic bank, knowing drag reduces MSE by 99.9\% relative to the no-history reader. (C) Cross-fitted choice using the other fold's observed outcomes, under raw and post-hoc relative-error objectives. Positive benefit favors per-model selection. (D) Choice predicted from diagnostic features in the separate linear ICL, sinusoidal ICL and four-frame W1 studies. Positive regret differences favor the performance/reference baseline. Bands in C--D retain the original 95\% intervals; strokes mark point estimates. Normalizations remain specific to each comparison.}
\label{fig:selection}
\medskip
\begingroup\small
\makeatletter\def\@captype{table}\makeatother
\caption{Training-choice regret in setting-specific normalized gain units (lower is better). These are development point estimates, compared within each column. Shading identifies the baseline and its diagnostic augmentation; paired intervals appear in Figure~\ref{fig:selection}D. Table~\ref{tab:allpred} includes all policies and raw MSE.}
\label{tab:decision-main}
\begin{tabular}{lrrr}\toprule
\textbf{\boldmath Policy} & \textbf{\boldmath Linear ICL} & \textbf{\boldmath Sinusoidal ICL} & \textbf{\boldmath W1}\\
\midrule
\rowcolor{KeyRowTint}
Performance/reference & 0.0666 & 0.0071 & 0.0332\\
\rowcolor{KeyRowTint}
Baseline + diagnostics & 0.1229 & 0.0698 & 0.0281\\
Progress & 0.0324 & 0.0071 & 0.0378\\
Fixed treatment & 0.0324 & 0.2956 & 0.0378\\
RankMe & 0.0324 & 0.1687 & 0.0269\\
LogME & 0.0324 & 0.0173 & 0.0307\\
\bottomrule\end{tabular}
\endgroup
\end{figure}

Adding diagnostic features does not reliably reduce regret relative to the performance/reference baseline. Regret increases in both ICL settings and decreases slightly in W1, but all three paired 95\% intervals span zero. In W1, the normalized-regret improvement accompanies a slightly higher raw MSE, $277.2$ versus $276.0$ in $10^{-6}$ units. The baseline already includes reference-value information. Training progress matches this baseline in sinusoidal ICL and has lower regret in linear ICL (Table~\ref{tab:decision-main}). A fixed procedure is competitive in linear ICL but performs poorly in sinusoidal ICL, where LogME also improves substantially over a fixed choice.

Across the eighteen four-frame W1 models, the observed advantage of selecting each model's best procedure in hindsight over the best fixed procedure is $0.0378$ in normalized gain units. This quantifies the observed selection space, rather than the expected-gain advantage $\mathcal H$; Appendix~\ref{app:selection} specifies the calculation. Early-ICL results with different access to response labels are reported there as well.

\subsection{Individualized versus fixed training procedures}\label{sec:individualized}
We next examine individualized choices using observed training outcomes directly, in a one-frame W1 setting with high reference value. Three non-mismatched families---native split, within-rollout and same-system---supply nine source models. The history, future controls and sixteen-step horizon are retained. Knowing drag lowers diagnostic-bank MSE by 99.9\% relative to a matched no-history reader (Figure~\ref{fig:selection}B).

Each model receives T0, T1 and T2. On one system fold, an outcome-based selector chooses either a procedure for each model or a single fixed procedure across models; both choices are evaluated on the other fold, and the folds are exchanged. Under raw MSE, the fixed choice is T2 in both folds. Individualized selection has an estimated benefit of $-0.3\%$ (95\% interval $[-1.3\%,\,0.9\%]$). High reference value therefore does not translate into an advantage for this finite-sample selection procedure.

Changing the error scale changes the preferred fixed procedure. Dividing each model's error by its own initial error within each fold preserves its procedure ranking, but changes its weight in the pooled objective. The preferred fixed procedure switches from T2 to T1; individualized selection again offers no reliable gain, with an estimate of $-1.0\%$ ($[-8.1\%,\,3.4\%]$). Figure~\ref{fig:selection}A and C show the individual responses and both selection estimates.

\section{Discussion}
\label{sec:discussion}
\subsection{Parameterization and optimization dynamics}
\label{sec:optimization}
In physical prediction, readout and task performance improve at different stages. Updating the encoder can change the representation on which the existing predictor was trained. Even with a frozen encoder, its parameterization can affect subsequent optimization. A scalar example illustrates this dependence.

Consider $\mathbb E[x]=0$, $\mathbb E[x^2]=1$, $y=x$, a scalar representation $z=ax$ with $a\ne0$, and a prediction $bz=qx$, where $q=ab$ is fixed. An unregularized linear probe recovers $x$ perfectly for every $a$, and the initial predictions and task losses are identical. Holding the encoder fixed, one population gradient-descent step of size $\eta>0$ on $L=\tfrac12\mathbb E[(bz-y)^2]$ gives
\begin{equation}
 b^+=b-\eta a(q-1),\qquad q^+=q-\eta a^2(q-1).
 \label{eq:scale}
\end{equation}
After $K$ steps,
\begin{equation}
 L_K=\tfrac12(q-1)^2(1-\eta a^2)^{2K}.
 \label{eq:scalar-loss}
\end{equation}
For $q\ne1$, convergence requires $0<\eta a^2<2$. Representation scale changes the rate and stability of improvement while preserving initial predictions and decodability. Initial outputs under a shared substitution $x\mapsto x'$ also remain $qx'$. This illustrates parameterization-dependent optimization \citep{naturalgradient}. Appendix~\ref{app:optimizer-scale} gives the corresponding first-step calculation for AdamW.
The example shows how identical initial predictions and decodability can coexist with different optimization responses. In the physical-prediction experiments, a temporary mismatch between the updated representation and its predictor offers a plausible explanation for the observed delay in prediction improvement.

\subsection{Implications and limitations}
The training trajectories suggest following the representation and its predictor together when choosing what to update. Reference policies quantify performance supported by task information; adapting the original model also depends on the components updated and the budget. In Ant-Dir, the random and end-to-end families respond in ways compatible with the readout-based intuition, without establishing that readout predicts the preferred procedure.

Individualized selection can improve on the best fixed procedure only when no single procedure is optimal across models. Diagnostics must contain information about relative gains, and a selector must learn to use it. Our feature-based selection experiments evaluate these conditions jointly rather than isolating each one. Training progress and reference information provide a competitive baseline. The one-frame study also shows that changing error aggregation can change the preferred fixed procedure: both the available information and the decision objective matter.

The three-seed controlled comparisons and small collections of independent source trajectories leave several effects imprecisely estimated. The studies use development outcomes; they do not establish a procedure-selection rule that transfers across model families or configurations. Larger model collections could test whether the observed training-response patterns support such choices.

\section{Conclusion}
We investigated whether representation diagnostics can guide further training. Similar initial linear readout scores and prediction errors can accompany different training responses, and decoded task information can support higher reference performance while adaptation gains vary with the update procedure and training budget. In the studied settings, additional diagnostics did not reliably improve selection over selectors using performance, reference information and training progress. Diagnostics intended to guide training should therefore be evaluated by the subsequent outcomes they predict and the training decisions they improve.

\bibliography{references}
\bibliographystyle{tmlr}
\clearpage
\appendix
\section{Experimental environments}
\label{app:environments}
The main comparisons use controlled physical prediction, synthetic in-context regression and offline task-conditioned control. This appendix specifies the task variables and data roles; architectures and training procedures are in Appendix~\ref{app:training}.
\subsection{Planar damped-force prediction}
\paragraph{W1 dynamics.}
W1 is a deterministic planar damped-force system with state $(p_x,p_y,v_x,v_y)$,
unit mass, and dynamics $\dot p=v$, $\dot v=u-\gamma v$. Its scalar drag is
uniform on $[0.5,4]$ and fixed within a system. The simulator uses the exact
constant-force solution at time step $0.05$, producing 64 states per rollout
and eight rollouts per system. Initial positions are uniform in $[-1,1]^2$;
speed is uniform on $[0,2]$ with uniform planar direction. Piecewise-constant
force segments last 3--8 steps. Each segment is zero with probability 0.3;
otherwise magnitude is uniform on $[0,4]$ with uniform direction. The controlled comparison uses a fixed corpus; the configuration study uses independently generated data specified in Appendix~\ref{app:independent-w1}. The four-frame and one-frame studies use this dynamics family with different query interfaces.

The physical corpus contains 1,000 training systems and 200 development systems. The latter are partitioned by system identity into 50 calibration, 75 diagnostic and 75 effect systems. An evaluation bank has 32 windows per system: eight query rollouts at anchors 23, 25, 28 and 31. A separate donor rollout supplies 24 states and 23 actions; the consumer predicts the horizon-16 endpoint from a four-frame query and known future controls. The one-frame condition changes only the query length and trains new readers. Full-bank endpoint scores and 25-system trajectory scores remain separate.

\subsection{Synthetic in-context regression}
Linear tasks use eight input features and an intercept, all nine coefficients drawn independently from a standard normal distribution. Inputs are standard normal and label-noise standard deviation is 0.1. Sinusoidal tasks use
\[
 y(x)=\sum_{j=1}^{3}a_j\sin(\omega_jx),\qquad a_j\sim\mathcal U[-1,1].
\]
The three fixed frequencies are generated by the $5\operatorname{rand}(1,3)$ rule at seed 1, without an additional $2\pi$ factor. Sinusoidal source training has no label noise. Functions and examples are generated online during training.

Each setting has 8,192 probe-training functions and separate banks of 4,096 calibration, 4,096 diagnostic and 4,096 effect functions. Main evaluation uses 72 context and 72 query points. The fixed sensitivity conditions vary context size (16, 32, 72, 128), query distribution (same, wide, far), and context-noise standard deviation (linear: 0.1/0.3/1.0; sinusoidal: 0/0.1/0.3). Wide queries multiply the base query by three; far queries use $0.1x$ plus an independent direction of length three. Conditions share factors and paired random draws and are not independent source replications.

\subsection{Offline task-conditioned control}
Ant-Dir has a target angle $\alpha$ with unit direction $d_\alpha$ represented by $(\cos\alpha,\sin\alpha)$, 27 observation coordinates and eight action coordinates. Its recorded corpus has twenty training tasks and 1,800,000 training transitions. Development evaluation uses ten tasks and twenty fixed context/reset pairs per task, with reset seeds 50000--50019 and a 200-step horizon. Episodes and resets are averaged before source-level uncertainty is assessed. All reported outcomes use the development tasks.

The additional Hopper-Param reference study has twelve observation and three action coordinates, with a 41-coordinate descriptor covering recorded body masses, inertias, damping and friction. It uses a fixed 200-step horizon without health termination. Its reference comparison is reported in Appendix~\ref{app:additional}.

\section{Models and training procedures}
\label{app:training}
Table~\ref{tab:source-names} maps descriptive source names to configuration keys. Treatment labels are local to each setting. The \emph{Technical supplement}, Section S1, gives the complete architecture and objective recipes, optimizer settings, sampling and runtime details; configuration records accompany the numerical archive.
\begin{table}[!htbp]\centering\small
\caption{Physical-prediction source names and configuration keys. Tables abbreviate Within-rollout, Same-system and Mismatched-system as Within, Same and Mismatched.}
\label{tab:source-names}
\begin{tabular}{lll}\toprule
\textbf{\boldmath Source} & \textbf{\boldmath Configuration key} & \textbf{\boldmath Source objective / history relation}\\
\midrule
Monolithic & B0 & Single context code; native prediction\\
Native split & B0\_split & Split code; native prediction\\
Within-rollout & B1 & Alignment within one rollout\\
Same-system & B2 & Alignment across same-system rollouts\\
Cross-prediction & B3 & Same-system alignment and cross-context prediction\\
Mismatched-system & random\_B2 & Alignment through an incorrect system relation\\
\bottomrule\end{tabular}\end{table}
\subsection{Physical prediction}\label{sec:nonmeta-methods}
The controlled collection has six source families, three seeds each and 20,000 source updates. A history Transformer has width 192, four layers, eight heads and dropout 0.1. Monolithic sources expose 128 code coordinates; split sources expose 64 persistent coordinates alongside 64 transient coordinates. The native objective predicts future latents at horizons 1/4/16 and uses SIGReg \citep{lejepa} with weight 0.02. Relational variants add persistent VICReg-style alignment \citep{vicreg}; cross-prediction adds a cross-context objective. Mismatched-system sources retain a fixed incorrect pairing relation.

The reader combines a width-128 GRU over query states and controls, a condition-to-64 GELU projection and a 289--256--256--4 GELU MLP. Known future controls are padded to 32 steps with validity masks. State/control normalization uses source-training data; code standardization uses 8,192 training histories and remains fixed during continuation. The no-context code is zeroed after normalization. The known-factor reader receives scalar drag instead of a history code.

Base readers use 10,000 AdamW updates, effective batch 512, learning rate $3\times10^{-4}$, weight decay 0.05, 500-step warmup, cosine decay and norm clipping at one. T1 adds 2,000 reader updates. T0/T2 first use 4,000 source updates on the native objective, with T2 adding raw-code same-system MSE alignment calibrated to 10\% of native loss. Native and alignment batches contain 48 pairs and 96 examples. Branches share native samples, optimizer restore/reset policy and reader schedules. Available source moments and base-reader moments are restored; any source reset is shared by T0 and T2.

Three known-factor readers use the same base recipe. Decoded drag is injected without clipping. Diagnostic errors use training-state normalization; task contrasts use raw coordinate MSE, averaged over coordinates, windows within system and then systems. Natural-source and configuration-study differences are specified in Appendix~\ref{app:w1-results}. Source selection and continuation evaluation use development data.

\subsection{In-context regression}
Context and prediction Transformers each have four layers, width 256, four heads, feed-forward width 512 and zero dropout; the context code has 256 dimensions. Sources use Adam with learning rate $10^{-4}$, zero weight decay, batch 128 and 7,000 FP32 updates. Context length is sampled from 16--128 with equally many queries; functions and examples are generated online. Five linear-ICL objectives and two sinusoidal sampling rules each use three source seeds. Checkpoints at 2,800 and 7,000 updates provide 30 and twelve evaluated models from fifteen and six trajectories.

T0 retains the native objective; T1 freezes the context encoder; T2 adds same-function alignment between two disjoint context subsets. Each uses 1,400 updates with paired data and inherited Adam moments, restricted to the consumer for T1. Alignment compares L2-normalized codes with both sides receiving gradients. Twenty fixed training batches set its coefficient to $0.1\overline L_{\rm native}/\overline L_{\rm align}$, falling back to one below alignment loss $10^{-12}$. Calibration restores randomness. Native losses retain their existing auxiliary terms, so T2 strengthens alignment in an already aligned source.

The objectives derive from \citet{latenticl}: standard prediction, unit-weight factor supervision, context alignment and stochastic bottlenecks with KL weights zero or $10^{-3}$. The bottleneck has 256 diagonal-Gaussian coordinates; probes read its mean, while consumer scores average eight fixed noise draws. Sinusoidal sources use either standard or nearby-query sampling. Three known-factor references use the same predictor and 7,000-update recipe. No-context evaluation passes an empty context through the unchanged encoder.

\subsection{Offline meta-RL models}
\label{sec:meta-methods}\label{app:meta-hyperparameters}
All variants use a shared SAC/CQL backend \citep{sac,cql}: a tanh-Gaussian actor, twin critics and targets with two 256-unit ReLU layers, learning rate $3\times10^{-4}$, discount 0.99, target update 0.005, entropy coefficient 0.2 and conservative-loss coefficient 2. CQL uses ten uniform and ten policy actions with proposal-density corrections. Time limits are not terminals. Evaluation uses deterministic actions. The rollout runtime is Gym 0.18.0, mujoco-py 2.1.2.14 and MuJoCo 210.

Ant's encoder maps 63-dimensional transitions through 128--128 hidden layers to 41 coordinates. Mean aggregation gives actor/critic input widths 68/76. Each update samples sixteen task slots, one context episode and sixteen RL transitions per slot. Three seeds share RL initialization and paired sampling across variants. All sources receive 200,000 downstream updates. FOCAL-style uses a task-metric objective; UNICORN-style adds dynamics/reward reconstruction; end-to-end sources learn through critic gradients; random sources keep the encoder fixed \citep{focal,unicorn}. CORRO-style additionally uses 1,406,300 VAE updates and 200,000 contrastive updates, then learns an attention aggregator with a frozen encoder \citep{corro}. It appears in the state assessment, with its extra pretraining recorded separately.

References train three task-informed and three task-blind policies for 200,000 updates at batch 256. They share input dimensions and training-only normalization; the blind policy zeroes task coordinates. Ant receives the two direction coordinates, and Hopper the 41-coordinate descriptor. Table~\ref{tab:meta-gradients} summarizes source gradient paths; adaptation budgets and uncertainty appear in Appendix~\ref{app:ant-results}.
\begin{table}[!ht]
\centering\small
\caption{Gradient paths during source training. $\mathcal E$ is the transition encoder and $\mathcal A$ the context aggregator. All but CORRO-style use parameter-free mean pooling. Actor and target branches do not update either representation module. UNICORN-style additionally updates its decoder through reconstruction. These are source masks; T1 and T3 explicitly change them.}
\begin{tabular}{lcccc}
\toprule
\textbf{\boldmath Source variant} & \textbf{\boldmath Auxiliary $\mathcal E$ update} & \textbf{\boldmath Critic $\mathcal E$ update} & \textbf{\boldmath Critic $\mathcal A$ update} & \textbf{\boldmath Extra pretraining}\\
\midrule
FOCAL-style&Metric&No&No&None\\
UNICORN-style&Metric+reconstruction&No&No&None\\
CORRO-style&No&No&Yes&VAE+InfoNCE\\
End-to-end&No&Yes&No&None\\
Random&No&No&No&None\\
\bottomrule
\end{tabular}

\label{tab:meta-gradients}
\end{table}

\section{Diagnostics and evaluation}
\label{app:diagnostics}
\label{app:nonmeta-details}
\subsection{Diagnostics for regression tasks}
\paragraph{Decodability, context dependence and task value.}
Let $z$ denote the measured context or history code, $x$ the unchanged current
query, and $\theta$ the known task or physical factors. In linear and sinusoidal ICL and W1,
decodability is operationalized by a held-out linear factor probe:
\begin{equation}
 \widetilde F=R^2(\theta,\widehat\theta(z)) /
 R^2(\theta,\widehat\theta_{\rm ref}(\theta)).
\end{equation}
The denominator uses the same ridge-probe pipeline with the true factors as
its representation; it is not assumed to equal one. Neither $R^2$ nor the
ratio is clipped. This measures recoverability of the specified factors through the chosen probe. Probes are fitted on a
training bank, regularized using a separate calibration bank, and scored on
$D_{\rm diag}$. The consumer and the measured representation are unchanged
by this diagnostic fit.

For regression, $U_{\rm dep}$ is the mean squared displacement between the
consumer's baseline and context-swapped predictions at the same query.
The ICL settings use native output units; W1 uses the fixed training-state normalization.
It measures sensitivity, which can be large without useful dependence.
Where legal counterfactual targets exist, $U_{\rm corr}$ is the pooled
projection of the prediction displacement onto the target displacement,
$\sum\langle\Delta\widehat y,\Delta y\rangle/\sum\|\Delta y\|^2$;
it is not clipped to $[0,1]$. In W1 the counterfactual changes only drag in
an exact simulator replay from the unchanged query endpoint and future controls.

Task scores $S$ have larger-is-better sign: negative MSE for regression and episodic return for control. A separately trained, fixed known-factor
consumer defines $S_{\rm ref}$; its measured performance is the empirical reference. $S_{\rm dec}$ uses that same consumer with
probe-decoded factors, without replacing or refitting it. Define
\begin{align}
 V_{\rm realized}&=S_{\rm ctx}-S_{\rm noctx}, &
 V_{\rm potential}&=S_{\rm ref}-S_{\rm noctx},\\
 \rho&=V_{\rm realized}/V_{\rm potential}, &
 \delta&=(S_{\rm dec}-S_{\rm noctx})/V_{\rm potential}.\label{eq:ratios}
\end{align}
These dimensionless ratios can lie outside $[0,1]$; invalid denominators are
recorded as missing. The denominator must strictly exceed both zero and a
fixed calibration threshold: half the width of the learned-reference score's
95\% percentile interval from 10,000 calibration-unit bootstrap draws, after
averaging the three reference seeds. The response target uses a different gap,
\begin{equation}
 G_i(t)=\frac{S_{{\rm ctx},i}^{\rm after}(t)-S_{{\rm ctx},i}^{\rm before}}
 {S_{{\rm ref},i}^{\rm before}-S_{{\rm ctx},i}^{\rm before}}.
\end{equation}
Its reference and validity threshold remain anchored before treatment.
Diagnostic features use $D_{\rm diag}$; paired treatment outcomes use a separate
$D_{\rm effect}$. Validity is checked separately for each denominator.

\paragraph{Probe fitting and auxiliary features.}
In the controlled W1 and ICL studies, ridge penalties are selected by grouped calibration CV; normalization is fitted on training data, and the diagnostic bank remains separate. RankMe uses singular-value entropy of raw diagnostic codes; LogME uses factor-label evidence. Both supply auxiliary feature baselines. ICL continuations share data across procedures and checkpoints. Exact grids, stochastic-bottleneck evaluation, seeds and numerical conventions are given in Technical supplement S2. Natural-source and configuration-study probe fitting follows Appendix~\ref{app:independent-w1}.
\subsection{Diagnostics for offline control}
\paragraph{Probe and behavioral measurements.}
A task-grouped ridge probe maps embeddings to physical task descriptors, using twenty training tasks and 32 contexts per task. Five-fold task-held-out validation selects regularization; feature and target scaling is fitted within each fold. The refitted probe is evaluated on ten development tasks with twenty contexts each. Formation $F$ is raw, unclipped macro-$R^2$. Technical supplement S2 specifies penalties, scaling and tie conventions.

Usage measurements compare actions at identical observations while exchanging task contexts. The design includes all 45 unordered development-task pairs and fifty observation queries per pair. $U_{\rm dep}$ is the mean RMS action difference normalized by action half-range; $U_{\rm corr}$ is its cosine alignment with the action difference of the task-informed reference, whose differences are averaged across the three reference seeds before taking the cosine. Results average states within pairs and then pairs equally. Action half-ranges are one; near-zero differences use threshold $10^{-6}$ and explicit coverage. Each task pair contributes 25 query states from each task. A separate return diagnostic is
\begin{equation}
 \rho=\frac{J_{\rm ctx}-J_{\rm mean\text{-}z}}{J_{\rm ref}-J_{\rm mean\text{-}z}},
\end{equation}
when the denominator exceeds $10^{-6}$. Here $J_{\rm mean\text{-}z}$ uses an equal-task mean embedding from the training tasks, whereas $J_{\rm ref}$ averages the three task-informed references. This control differs from the task-specific expanded-context average.

For $J_{\rm decode}$, the probe prediction supplies the task input of each frozen task-informed reference policy. The true environment task is unchanged. Ant predictions are clipped to the training-coordinate box and projected to a unit direction within that box, with a fixed near-zero fallback. These bounded injection inputs do not replace the raw predictions used for $F$. Uncertainty preserves the three source and three reference seed axes.

The supplementary diagnostic protocol records the state-screening thresholds and their outcomes.
The symbols $U_{\rm dep}$, $U_{\rm corr}$ and $\rho$ denote setting-specific diagnostics: their definitions above differ between regression and control, and their values are not pooled across settings. In control $F$ is raw macro-$R^2$, whereas $\widetilde F$ denotes the reference-normalized regression readout.
\subsection{Statistical analysis}
Most source-family comparisons use three independent training seeds. Their evaluation episodes, continuation repeats and source--reference combinations quantify outcomes for those sources; they are not additional independent source models. Physical and ICL analyses use the grouped bootstrap procedures specified with each study. Initial meta-RL summaries use source-seed Student-$t$ intervals with two degrees of freedom. The Ant adaptation comparisons use the separately specified empirical bootstrap, preserving source and reference axes. The whitening comparison additionally resamples tasks. These intervals have different conditional scopes and are not pooled across settings.

Feature-based prediction intervals preserve source trajectories and checkpoint pairing but do not refit the selector within every bootstrap draw. The one-frame choice analysis instead reselects both policies within every draw. Its relative-error sensitivity analysis is labeled post-hoc and retains that distinction (Appendix~\ref{app:relative-selection}).

\subsection{Representation scale under an adaptive update}
\label{app:optimizer-scale}
Consider the scalar model from Section~\ref{sec:optimization}: $z=ax$, $y=x$, $q=ab$, $a\ne0$, and $L=\tfrac12\mathbb E[(bz-y)^2]$, with $\mathbb E[x^2]=1$. Holding $a$ fixed gives $\nabla_bL=a(q-1)$.
AdamW \citep{adamw}, with zero-initialized moments, bias correction, decay $\lambda$ and denominator offset $\varepsilon>0$, gives
\begin{equation}
 q^+=(1-\eta\lambda)q-
 \eta\frac{a^2(q-1)}{|a(q-1)|+\varepsilon}.
 \label{eq:adam-scale}
\end{equation}
For fixed initial $q$, the update depends on representation scale $a$ despite identical predictions and perfect linear readout.

\section{Additional physical-prediction results}
\label{app:w1-results}
\label{sec:nonmeta-results}
The single-continuation, matched-update and repeated-continuation comparisons use the evaluation banks and source grouping specified below.
\subsection{Matched-update continuation}
\label{app:strength-native}

The T2--T1 comparison includes extra source updates. After its outcomes were known, a matched-update T0--T2 study added T0 repeats 1 and 2 for within-rollout and mismatched-system (twelve runs). With existing repeat 0 and T2 repeats, there are eighteen paired comparisons, averaged within three independent sources per family. T1 supplies the reader-only comparison. Appendix~\ref{app:treatment-separation} describes the preceding treatment-separation analysis.

Both procedures use 4,000 source and 2,000 reader updates on the four-frame, horizon-16 task. They share the checkpoint, native batches, reader order, optimizer initialization and schedules specified in Appendix~\ref{app:training}. Continuation seeds are listed in the supplementary configurations. Reader moments restore from the 10,000-update base fit; source moments follow the same inherited restore/reset policy. T2 adds alignment computation and retains the fixed mismatched pairing map in the native objective. The extra alignment computation is included in T2's matched update count.
Raw coordinate MSE is evaluated on the same 75 development effect systems,
keeping the 32 windows of each system together. The analysis uses 10,000
bootstrap draws, resampling source trajectories within each family
and sharing paired system draws across treatments. The two family-specific intervals
are 97.5\% intervals, with Bonferroni correction for two comparisons; the
between-family contrast has a 95\% interval.

\begin{table}[t]
\centering
\small
\setlength{\tabcolsep}{5pt}
\caption{Matched-source-update W1 control study. All entries are raw coordinate
MSE or differences multiplied by $10^6$; lower MSE is better and positive
T0$-$T2 favors alignment. Each family has three source trajectories and three
paired continuation repeats per source. T1 is a descriptive comparator.}
\begin{tabular}{lrrrr}\toprule
\textbf{\boldmath Source family} & \textbf{\boldmath T0} & \textbf{\boldmath T1} & \textbf{\boldmath T2} & \textbf{\boldmath T0$-$T2 [97.5\% CI]}\\
\midrule
Within & 929.20 & 930.07 & 928.14 & $1.06\;[-7.54,\,8.35]$\\
\rowcolor{KeyRowTint}
Mismatched & 897.93 & 884.08 & 310.95 & $586.98\;[403.46,\,827.25]$\\
\bottomrule\end{tabular}

\label{tab:strength-native}
\end{table}

The directly tested between-family difference is $585.92\times10^{-6}$, with 95\% interval $[423.07,\,787.01]\times10^{-6}$.
\subsection{Additional endpoint and nonlinear-probe results}
\label{app:w1-probes}
\begin{table}[htbp]\centering\small
\caption{Single-continuation W1 task MSE $\times10^6$, averaged over three source seeds and the full 75-system effect bank. The table reports one continuation per source; Table~\ref{tab:strength-native} averages three. Best labels identify the lowest observed MSE for each seed. Within improves absolutely under all treatments. Shading marks the focal pair.}
\begin{tabular}{lrrrrl}
\toprule
\textbf{\boldmath Family} & \textbf{\boldmath Before} & \textbf{\boldmath T0} & \textbf{\boldmath T1} & \textbf{\boldmath T2} & \textbf{\boldmath Best by seed 0/1/2}\\
\midrule
Monolithic & 176.34 & 182.51 & 172.88 & 177.59 & T1,T1,T1\\
Split & 162.95 & 163.39 & 158.66 & 161.97 & T2,T1,T0\\
\rowcolor{KeyRowTint}
Within & 1282.19 & 930.40 & 932.99 & 928.87 & T0,T2,T2\\
Same & 37.00 & 41.85 & 35.92 & 36.86 & T2,T2,T1\\
Cross-pred. & 37.85 & 42.97 & 36.65 & 37.57 & T2,T2,T1\\
\rowcolor{KeyRowTint}
Mismatched & 1267.90 & 900.62 & 885.80 & 320.22 & T2,T2,T2\\
\bottomrule\end{tabular}
\label{tab:w1errors}
\end{table}
\begin{table}[htbp]\centering\small
\caption{All eighteen preintervention W1 probe comparisons. Each cell lists source seeds 0, 1 and 2 in order. Values are raw held-out $R^2$; the three readouts share each source's data split. Shading marks the focal pair.}
\label{tab:w1probes}
\begin{tabular}{lccc}\toprule
\textbf{\boldmath Source} & \textbf{\boldmath Linear} & \textbf{\boldmath MLP} & \textbf{\boldmath $k$NN}\\
\midrule
Monolithic & 0.9760, 0.9746, 0.9737 & 0.9826, 0.9819, 0.9826 & 0.9493, 0.9519, 0.9532\\
Split & 0.9803, 0.9793, 0.9791 & 0.9874, 0.9877, 0.9869 & 0.9766, 0.9788, 0.9772\\
\rowcolor{KeyRowTint}
Within & 0.2214, 0.2061, 0.2161 & 0.3280, 0.3387, 0.3268 & 0.2346, 0.2465, 0.2300\\
Same & 0.9962, 0.9961, 0.9962 & 0.9967, 0.9967, 0.9967 & 0.9969, 0.9971, 0.9971\\
Cross-pred. & 0.9960, 0.9960, 0.9963 & 0.9964, 0.9967, 0.9969 & 0.9966, 0.9971, 0.9970\\
\rowcolor{KeyRowTint}
Mismatched & 0.2056, 0.1911, 0.2153 & 0.3075, 0.3309, 0.3192 & 0.2450, 0.2830, 0.2709\\
\bottomrule\end{tabular}\end{table}
\paragraph{Readout specifications and uncertainty.}
The three readouts were the baseline ridge, a 128-unit ReLU MLP with scalar
output, and uniform Euclidean 15-nearest-neighbor regression. The MLP used
AdamW (learning rate $10^{-3}$, weight decay $10^{-4}$), batch 512, maximum
200 epochs, patience 20, minimum improvement $10^{-5}$, and a fixed initialization seed.
Training-only feature/target normalization was fixed; calibration selected
the best epoch using equal-system standardized MSE. $k$NN used training-only
feature normalization and fixed bank-order tie breaks. Readouts were fitted on probe-training histories, selected on calibration systems, and scored on the same diagnostic
systems. The primary comparison is raw $R^2$; common ridge reference
normalization and same-family reference normalization are retained as distinct
secondary summaries. T1 leaves the source fixed, so its readout is the pre-treatment readout on the same bank.

Readouts cover all eighteen starting models and both focal families after T1 and T2. The 97.5\% intervals account for testing two readout families. The bootstrap used 10,000 draws, source resampling within arms and shared
diagnostic-system draws, recomputing the $R^2$ denominator inside each
specified analysis draw.
The family comparison uses pre-treatment readouts.
\paragraph{Comparative nonlinear-readout increments.}
MLP and $k$NN improved mismatched-system's raw $R^2$ over the baseline ridge probe
by 0.1152 and 0.0623, respectively. However, the between-arm differences
in these increments were $-0.0014$ (97.5\% interval
$[-0.0479,\,0.0428]$) and $0.0398$ ($[-0.0161,\,0.0941]$).
Both nonlinear probes improve readout in each family; neither establishes a differential increment between families.

\subsection{Training trajectories and continuation budgets}
\label{app:budget-protocol}
\paragraph{Trajectory and repeat protocols.}
The trajectory study compares within-rollout and mismatched-system at three source seeds each, with T1 and T2.
A second standard cycle continues each phase's own
optimizer moments and random stream, restarts its phase schedule,
and reuses the initially calibrated alignment weight. T1 has 2,000 reader
updates per cycle; T2 has 4,000 source then 2,000 reader updates. The plotted
budget fraction divides by these respective budgets, not by common wall time
or FLOPs. Measurements occur at fixed deciles from zero to two cycles and at the T2 source/reader boundaries. Task errors along the trajectories use the same fixed subset of 25 effect systems; readouts use the diagnostic bank.
Full-75-system endpoint values at zero/one/two cycles are reported separately
on the full bank. The pre-specified endpoint comparisons
use 10,000 paired draws. Other times and readout trajectories
are descriptive; pointwise intervals are not simultaneous curve bands.

The repeat study adds continuation repeat IDs 1 and 2 to the repeat ID 0 for four source families:
Monolithic and same-system compare T0--T1 and within-rollout and mismatched-system compare T1--T2. The estimator first averages paired repeats within
source, then sources. Its 10,000 draws resample source
trajectories, paired repeats within sampled source occurrences, and a shared
effect-system draw. The independent training units remain the three source models per family.
\begin{figure}[!htbp]\centering
\includegraphics[width=\linewidth]{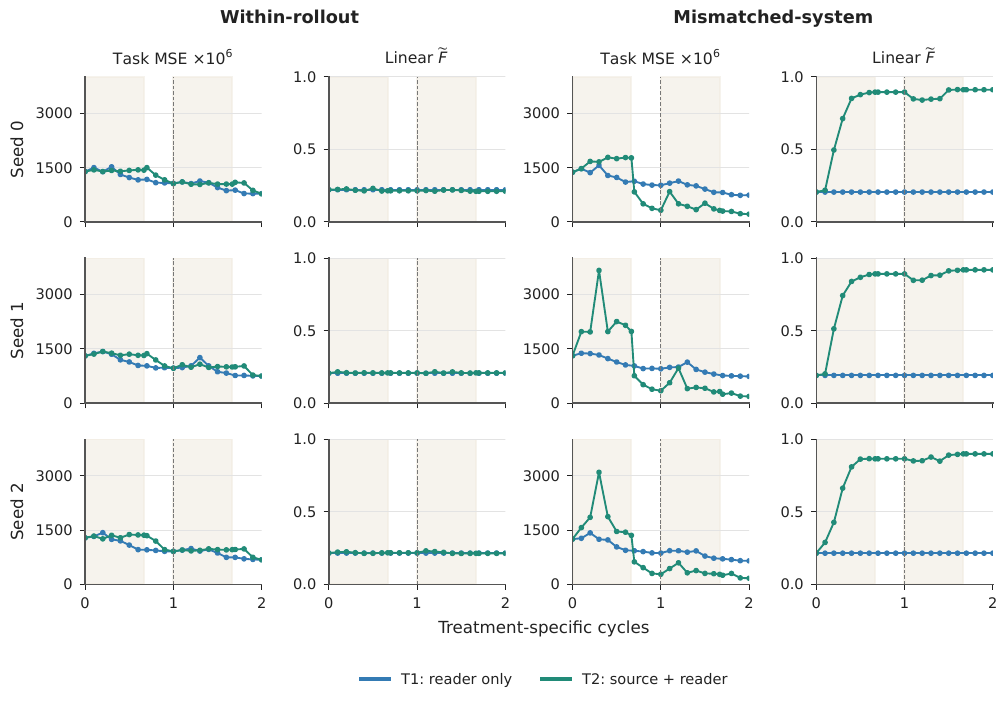}
\caption{Training trajectories for all six sources under T1 and T2. Rows are source seeds; the two column pairs show within-rollout and mismatched-system sources. Task MSE uses the same 25 systems throughout; the readout is reference-normalized $\widetilde F$. Shading marks T2 source updates; one cycle contains 2,000 reader updates for T1 and 4,000 source plus 2,000 reader updates for T2. Rows identify the independent source seeds; markers identify repeated measurements. Full-75-system endpoints are reported separately.}
\label{fig:g2b1}\label{fig:g2random}
\end{figure}

\paragraph{Full-bank endpoint and repeat contrasts.}
For within-rollout sources, both T1 and T2 reduced full-bank endpoint error through two standard cycles. Figure~\ref{fig:g2b1} separately shows the 25-system trajectories.
The additional benefit of T2 over T1 was
small and uncertain: $4.11\times10^{-6}$ at one cycle
($[-5.74,\,15.16]\times10^{-6}$) and $2.67\times10^{-6}$ at two
($[-5.49,\,10.56]\times10^{-6}$). In mismatched-system, the corresponding additional benefits were
$565.58\times10^{-6}$ ($[392.94,\,767.27]\times10^{-6}$) and
$466.97\times10^{-6}$ ($[334.88,\,618.12]\times10^{-6}$).

Two additional continuation seeds per source preserved this qualitative
pattern. Averaging the three paired repeats within each source gave
T1-minus-T2 contrasts of $1.93\times10^{-6}$
($[-6.71,\,10.93]\times10^{-6}$) for within-rollout and
$573.13\times10^{-6}$ ($[407.57,\,777.29]\times10^{-6}$) for mismatched-system.
For the separate T0-minus-T1 contrast, monolithic's interval crossed zero
($8.60\times10^{-6}$; $[-6.60,\,22.46]\times10^{-6}$), whereas same-system's was
positive ($5.15\times10^{-6}$; $[1.35,\,9.78]\times10^{-6}$).
\paragraph{Decoded-input consistency.}\label{app:w1-audit}
The diagnostic and effect banks use the same four-frame query and horizon-16
endpoint task on different, disjoint systems. Normalized and raw errors use the same predictions with their respective scaling. All $3\times2400=7200$ mismatched-system decoded-drag predictions lie in $[0.5,\,4]$. Clipping to this support therefore leaves the decoded-reference error and $\delta$ unchanged; out-of-range decoded inputs do not account for the negative $\delta$ in this comparison.

\FloatBarrier
\subsection{Pretraining without mismatched pairs}
\label{app:natural-w1}
This comparison uses two source families trained without mismatched pairs: within-rollout and native split. Both train for 20,000 source updates, with the same architecture, learning-rate schedule and optimizer settings. The within-rollout family uses nonoverlapping histories from one rollout and persistent-pair weight one; native split uses same-system sampling without the persistent-pair term. Both families use valid system relations, with different training objectives and history-pairing rules.

Ten seeds per family (200--209) use a fixed 20,000-update endpoint. The independently trained models are distinct from the five-seed configuration study in Appendix~\ref{app:independent-w1}, with shared data and development roles. This equal-budget design was specified after the configuration study and before observing its own outcomes.

Source optimization uses learning rate $3\times10^{-4}$, weight decay 0.05, 500 warmup updates, gradient clipping at one, 48 pairs per update, SIGReg weight 0.02 and BF16. Cross-prediction weight is zero. A separate FP32 reader trains for 10,000 updates. Both continuation branches restore the same source and reader states, retain base-reader normalization, and use 4,000 source plus 2,000 reader updates. T0 retains the native objective; T2 adds distinct-same-system history alignment, with its weight calibrated on twenty training batches. The reader, probe fitting, alignment calibration and continuation implementation are the same as in the configuration study.

The primary endpoint is raw coordinate MSE on 75 development effect systems, with 32 windows per system. The primary contrast is the within-rollout minus native-split difference in $D_i=E_i(T0)-E_i(T2)$. Ten thousand paired hierarchical bootstrap draws resample ten source-seed indices and 75 shared system indices. Per-family effects and source-relative reductions are secondary summaries with pointwise 95\% intervals. Initial linear probes use separate diagnostic systems.

Seed blocks pair source initialization and reader sampling across families. Code normalization remains source-specific, and the source history-pairing rule differs by family. The bootstrap preserves these blocks and shares system draws across families. Technical supplement S3 and the configuration files give the exact sampling schedules.

\begin{table}[htbp]\centering\small
\caption{Equal-budget W1 models pretrained without mismatched pairs. Each family trains for 20,000 source updates. Errors and $D=E(T0)-E(T2)$ are raw coordinate MSE $\times10^6$; initial $R^2$ uses separate diagnostic systems.}
\label{tab:natural-sources}
\begin{tabular}{llrrrrr}\toprule
\textbf{\boldmath Family} & \textbf{\boldmath Seed} & \textbf{\boldmath Initial $R^2$} & \textbf{\boldmath Initial MSE} & \textbf{\boldmath T0} & \textbf{\boldmath T2} & \textbf{\boldmath $D$}\\
\midrule
Within-rollout & 200 & 0.1233 & 1208.35 & 872.21 & 874.41 & $-2.20$\\
 & 201 & 0.0959 & 1267.56 & 946.01 & 940.91 & $5.10$\\
 & 202 & 0.1073 & 1197.09 & 897.98 & 897.42 & $0.56$\\
 & 203 & 0.1060 & 1242.15 & 941.99 & 940.08 & $1.91$\\
 & 204 & 0.1152 & 1306.80 & 979.13 & 974.75 & $4.38$\\
 & 205 & 0.1079 & 1175.08 & 830.45 & 831.91 & $-1.47$\\
 & 206 & 0.1214 & 1182.47 & 802.30 & 803.37 & $-1.07$\\
 & 207 & 0.1128 & 1211.85 & 888.96 & 885.71 & $3.25$\\
 & 208 & 0.1112 & 1175.58 & 853.70 & 845.58 & $8.13$\\
 & 209 & 0.1120 & 1083.83 & 812.89 & 804.80 & $8.09$\\
\addlinespace
Native split & 200 & 0.9767 & 161.83 & 166.16 & 201.90 & $-35.73$\\
 & 201 & 0.9749 & 156.44 & 154.55 & 178.88 & $-24.32$\\
 & 202 & 0.9721 & 176.41 & 192.38 & 201.38 & $-8.99$\\
 & 203 & 0.9745 & 186.04 & 173.03 & 227.84 & $-54.81$\\
 & 204 & 0.9760 & 156.13 & 181.91 & 271.11 & $-89.20$\\
 & 205 & 0.9735 & 179.49 & 175.74 & 172.77 & $2.98$\\
 & 206 & 0.9766 & 153.85 & 167.22 & 175.83 & $-8.61$\\
 & 207 & 0.9770 & 188.76 & 194.01 & 202.57 & $-8.56$\\
 & 208 & 0.9761 & 168.59 & 170.64 & 187.66 & $-17.02$\\
 & 209 & 0.9730 & 164.87 & 211.82 & 201.67 & $10.15$\\
\bottomrule\end{tabular}\end{table}
\begin{table}[htbp]\centering\small
\caption{Alignment effects after equal-budget W1 pretraining. Raw effects are multiplied by $10^6$. Relative effects are the mean source-specific $D/E(T0)$ in percent. Intervals resample source seeds and shared systems; the final row directly tests the primary difference between family effects.}
\label{tab:natural-effects}
\begin{tabular}{lrr}\toprule
\textbf{\boldmath Family / contrast} & \textbf{\boldmath Raw effect [95\% CI]} & \textbf{\boldmath Relative effect [95\% CI]}\\
\midrule
Within-rollout & $2.67\;[-2.56,\,7.83]$ & $0.30\;[-0.28,\,0.89]$\\
Native split & $-23.41\;[-65.73,\,-3.71]$ & $-13.57\;[-37.25,\,-2.46]$\\
\rowcolor{KeyRowTint}
Within-rollout $-$ native split & $26.08\;[4.74,\,68.90]$ & ---\\
\bottomrule\end{tabular}\end{table}

\FloatBarrier

\subsection{Sensitivity to training configuration}
\label{app:independent-w1}
The source design and analysis were fixed before observing the intervention outcomes. Five seeds (100--104) train in each of three families. Within-rollout and mismatched-system sources use 20,000 updates and persistent-pair weight one; native split uses no persistent-pair term and stops at 5,000 on the same 20,000-step schedule. All use zero cross-prediction weight, SIGReg weight 0.02, learning rate $3\times10^{-4}$, weight decay 0.05, warmup 500, clipping at one, 48 pairs per update and BF16. The source coefficients differ from those of the controlled comparison.

Data generation, history pairing and evaluation-role assignment use separate fixed random seeds, listed in the supplementary configuration records. There are 1,000 training, 200 development and 200 unscored sealed-test systems. Development roles remain 50 calibration, 75 diagnostic and 75 effect systems, with eight 64-state rollouts and the same 32 evaluation windows per system. No trained assets are shared with the companion study.

The reader follows Appendix~\ref{app:training}: 10,000 FP32 updates, four query frames, a horizon-16 residual prediction and fixed final-checkpoint selection. Code standardization uses 8,192 training histories and remains fixed in both branches. T0/T2 restore the same source and reader optimizer moments, then use new shared 4,000-step source and 2,000-step reader schedules. T2 adds raw-code MSE alignment from distinct same-system histories, weighted at $0.1\overline L_{\rm native}/\overline L_{\rm align}$ on twenty fixed training batches (fallback one below $10^{-12}$). Calibration restores buffers and random states. The auxiliary forward freezes observation BatchNorm running statistics and uses a separate random stream; native forwards remain in training mode. The two branches share native computations and random streams; T2 additionally evaluates the alignment loss.

The ridge probe fits the 50 calibration systems (32 rows each), with five system-grouped folds and penalties $10^{-6},\ldots,10^2$; ties choose the smaller penalty. It reports raw-drag $R^2$ on 75 diagnostic systems. Effect systems enter neither fitting nor regularization selection.

The primary endpoint is raw coordinate MSE, averaged over coordinates, 32 windows and equally weighted effect systems. The primary contrast is the within-rollout minus native/early difference in $D_i=E_i(T0)-E_i(T2)$. The 95\% paired hierarchical percentile interval uses 10,000 draws, resampling five matched source-seed indices and shared effect-system indices. Secondary outcomes are family effects, $D_i/E_i(T0)$ and the mismatched-family comparison. The early family differs in both training duration and pairing support.

Tables~\ref{tab:independent-sources} and~\ref{tab:independent-effects} report all sources and contrasts; per-system arrays accompany the submission.

\begin{table}[htbp]\centering\small
\caption{Independent W1: every source. Error columns and $D=E(T0)-E(T2)$ are raw coordinate MSE $\times10^6$ on the 75-system effect bank. Initial probes use the separate diagnostic bank. The table includes all fifteen sources.}
\label{tab:independent-sources}
\begin{tabular}{llrrrrr}\toprule
\textbf{\boldmath Family} & \textbf{\boldmath Seed} & \textbf{\boldmath Initial $R^2$} & \textbf{\boldmath Initial MSE} & \textbf{\boldmath T0} & \textbf{\boldmath T2} & \textbf{\boldmath $D$}\\
\midrule
Within-rollout & 100 & 0.0998 & 1200.59 & 881.81 & 884.08 & $-2.27$\\
 & 101 & 0.1197 & 1194.86 & 886.94 & 887.87 & $-0.93$\\
 & 102 & 0.1143 & 1181.26 & 860.67 & 857.68 & $2.99$\\
 & 103 & 0.1204 & 1197.67 & 879.84 & 881.40 & $-1.56$\\
 & 104 & 0.1178 & 1216.44 & 888.95 & 893.08 & $-4.13$\\
\addlinespace
Native split / early & 100 & 0.9186 & 421.37 & 223.72 & 221.47 & $2.25$\\
 & 101 & 0.9363 & 427.49 & 208.95 & 213.47 & $-4.51$\\
 & 102 & 0.9333 & 389.54 & 206.91 & 221.90 & $-14.99$\\
 & 103 & 0.9384 & 428.55 & 184.75 & 205.68 & $-20.93$\\
 & 104 & 0.9306 & 412.67 & 217.76 & 212.93 & $4.82$\\
\addlinespace
Mismatched-system & 100 & 0.1864 & 1254.67 & 910.69 & 927.94 & $-17.25$\\
 & 101 & 0.1261 & 1162.33 & 908.45 & 911.97 & $-3.52$\\
 & 102 & 0.1622 & 1180.07 & 869.06 & 895.43 & $-26.37$\\
 & 103 & 0.1376 & 1193.60 & 892.04 & 916.20 & $-24.16$\\
 & 104 & 0.1796 & 1228.78 & 908.42 & 927.48 & $-19.06$\\
\bottomrule\end{tabular}\end{table}
\begin{table}[htbp]\centering\small
\caption{Independent W1 effects with paired 95\% source--system intervals. Raw effects are multiplied by $10^6$; relative effects average source-specific $D/E(T0)$ and are percentages. The final row directly estimates the prespecified difference between family effects.}
\label{tab:independent-effects}
\begin{tabular}{lrr}\toprule
\textbf{\boldmath Family / contrast} & \textbf{\boldmath Raw effect [95\% CI]} & \textbf{\boldmath Relative effect [95\% CI]}\\
\midrule
Within-rollout & $-1.18\;[-7.61,\,4.85]$ & $-0.13\;[-0.84,\,0.56]$\\
Native split / early & $-6.67\;[-24.09,\,8.62]$ & $-3.50\;[-12.46,\,3.81]$\\
Mismatched-system & $-18.08\;[-50.46,\,11.87]$ & $-2.02\;[-5.53,\,1.31]$\\
\rowcolor{KeyRowTint}
Within-rollout $-$ native/early & $5.49\;[-11.75,\,24.32]$ & ---\\
\bottomrule\end{tabular}\end{table}
\begin{figure}[!htbp]\centering
\includegraphics[width=\linewidth]{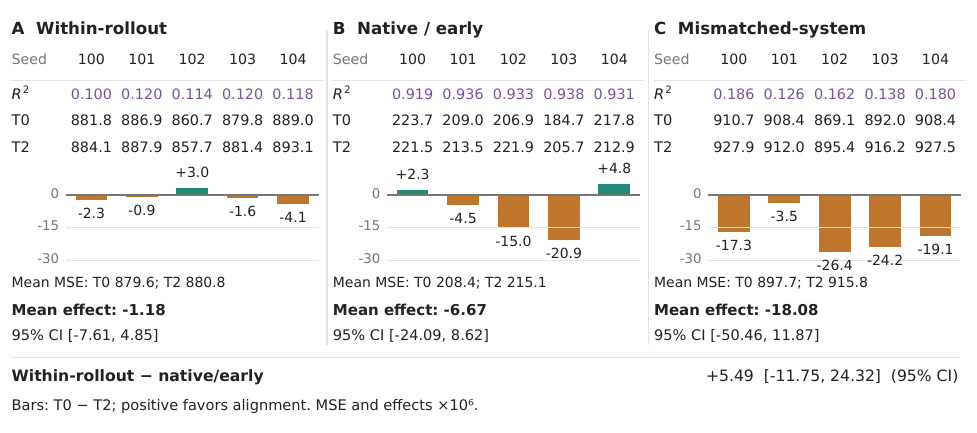}
\caption{W1 configuration study: five models per family. Each strip retains every initial linear readout and paired T0/T2 endpoint; signed bars show the additional alignment effect, T0 minus T2, on a shared scale. Family summaries and the bottom between-family contrast retain the paired 95\% source--system intervals. Positive effects favor alignment. Task errors use 75 effect systems. Native/early sources train for 5,000 updates and the other families for 20,000; these are different starting configurations.}
\label{fig:world-independent}\end{figure}
\FloatBarrier

\section{Additional offline-control results}
\label{app:ant-results}
\label{sec:meta-results}
\subsection{Environment selection and initial diagnostics}
\label{app:additional}
The Ant study followed the Hopper-Param reference comparison in Table~\ref{tab:meta-value-gate}.

Task-informed and task-blind references use matching input dimensions and three training seeds, with the blind task coordinates zeroed. Ant was selected because its reference advantage met the specified positive-difference, 20\% relative-gain and nonoverlapping-interval criteria; Hopper did not. The comparison is therefore part of environment selection. Relative gain divides by absolute informed return, and marginal intervals use source-seed Student-$t$ with two degrees of freedom.
\begin{table}[!htbp]
\centering\small
\caption{Reference-value criterion. Brackets are separate marginal 95\% Student-$t$ intervals over three training seeds, conditional on ten development tasks and twenty resets per task. Informed-minus-blind differences are $-63.52$ and $84.46$, respectively; point relative differences are $-42.41\%$ and $103.85\%$. Raw-return ratios depend on the reward zero point.}
\begin{tabular}{lrrl}\toprule
\textbf{\boldmath Environment} & \textbf{\boldmath Task-informed return} & \textbf{\boldmath Task-blind return} & \textbf{\boldmath Reference criterion}\\
\midrule
Hopper-Param & $149.76\;[112.29,\,187.22]$ & $213.28\;[196.62,\,229.93]$ & Not met\\
\rowcolor{KeyRowTint}
Ant-Dir & $81.33\;[60.07,\,102.60]$ & $-3.13\;[-9.34,\,3.08]$ & Met\\
\bottomrule\end{tabular}

\label{tab:meta-value-gate}
\end{table}

\paragraph{Initial diagnostics.}
The state assessment includes FOCAL-style, CORRO-style, UNICORN-style, end-to-end and random variants. Table~\ref{tab:antstateci} retains all measured state scores and their source-seed Student-$t$ intervals. CORRO-style has additional VAE and contrastive pretraining and is not an equal-total-budget comparison. It was not part of the four-variant adaptation study.
\begin{table}[htbp]\centering\small
\caption{Ant state assessment: means and 95\% source-seed Student-$t$ intervals ($n=3$, two degrees of freedom). Dimensionless measurements appear above, episodic returns below. Unbounded interval endpoints are retained.}
\label{tab:antstateci}
\begin{tabular}{lcccc}\toprule
\textbf{\boldmath Variant} & \textbf{\boldmath $F$} & \textbf{\boldmath $U_{\rm dep}$} & \textbf{\boldmath $U_{\rm corr}$} & \textbf{\boldmath $\rho$}\\
\midrule
FOCAL-style & \begin{tabular}{@{}c@{}}$0.660$\\{}$[0.618,\,0.702]$\end{tabular} & \begin{tabular}{@{}c@{}}$0.320$\\{}$[0.312,\,0.328]$\end{tabular} & \begin{tabular}{@{}c@{}}$0.609$\\{}$[0.556,\,0.662]$\end{tabular} & \begin{tabular}{@{}c@{}}$0.711$\\{}$[0.458,\,0.965]$\end{tabular}\\
CORRO-style & \begin{tabular}{@{}c@{}}$0.424$\\{}$[-0.719,\,1.568]$\end{tabular} & \begin{tabular}{@{}c@{}}$0.121$\\{}$[-0.368,\,0.611]$\end{tabular} & \begin{tabular}{@{}c@{}}$0.216$\\{}$[-0.690,\,1.122]$\end{tabular} & \begin{tabular}{@{}c@{}}$0.311$\\{}$[-1.051,\,1.674]$\end{tabular}\\
UNICORN-style & \begin{tabular}{@{}c@{}}$0.726$\\{}$[0.699,\,0.754]$\end{tabular} & \begin{tabular}{@{}c@{}}$0.331$\\{}$[0.318,\,0.344]$\end{tabular} & \begin{tabular}{@{}c@{}}$0.614$\\{}$[0.590,\,0.637]$\end{tabular} & \begin{tabular}{@{}c@{}}$0.768$\\{}$[0.591,\,0.945]$\end{tabular}\\
End-to-end & \begin{tabular}{@{}c@{}}$0.915$\\{}$[0.884,\,0.947]$\end{tabular} & \begin{tabular}{@{}c@{}}$0.363$\\{}$[0.341,\,0.386]$\end{tabular} & \begin{tabular}{@{}c@{}}$0.696$\\{}$[0.662,\,0.731]$\end{tabular} & \begin{tabular}{@{}c@{}}$0.820$\\{}$[0.475,\,1.165]$\end{tabular}\\
Random & \begin{tabular}{@{}c@{}}$0.281$\\{}$[0.265,\,0.297]$\end{tabular} & \begin{tabular}{@{}c@{}}$0.162$\\{}$[0.130,\,0.195]$\end{tabular} & \begin{tabular}{@{}c@{}}$0.189$\\{}$[0.039,\,0.340]$\end{tabular} & \begin{tabular}{@{}c@{}}$0.221$\\{}$[0.043,\,0.399]$\end{tabular}\\
\bottomrule\end{tabular}
\par\vspace{6pt}
\begin{tabular}{lccc}\toprule
\textbf{\boldmath Variant} & \textbf{\boldmath $J_{\rm ctx}$} & \textbf{\boldmath $J_{\rm decode}$} & \textbf{\boldmath $J_{\rm mean\text{-}z}$}\\
\midrule
FOCAL-style & \begin{tabular}{@{}c@{}}$57.57$\\{}$[36.52,\,78.62]$\end{tabular} & \begin{tabular}{@{}c@{}}$84.31$\\{}$[74.88,\,93.74]$\end{tabular} & \begin{tabular}{@{}c@{}}$-0.84$\\{}$[-2.58,\,0.91]$\end{tabular}\\
CORRO-style & \begin{tabular}{@{}c@{}}$23.85$\\{}$[-90.13,\,137.83]$\end{tabular} & \begin{tabular}{@{}c@{}}$61.38$\\{}$[-14.51,\,137.28]$\end{tabular} & \begin{tabular}{@{}c@{}}$-1.31$\\{}$[-5.09,\,2.48]$\end{tabular}\\
UNICORN-style & \begin{tabular}{@{}c@{}}$62.32$\\{}$[47.76,\,76.88]$\end{tabular} & \begin{tabular}{@{}c@{}}$90.26$\\{}$[80.11,\,100.41]$\end{tabular} & \begin{tabular}{@{}c@{}}$-0.58$\\{}$[-1.06,\,-0.11]$\end{tabular}\\
End-to-end & \begin{tabular}{@{}c@{}}$66.50$\\{}$[38.08,\,94.91]$\end{tabular} & \begin{tabular}{@{}c@{}}$89.49$\\{}$[83.61,\,95.37]$\end{tabular} & \begin{tabular}{@{}c@{}}$-1.08$\\{}$[-2.03,\,-0.12]$\end{tabular}\\
Random & \begin{tabular}{@{}c@{}}$11.64$\\{}$[-3.74,\,27.02]$\end{tabular} & \begin{tabular}{@{}c@{}}$63.03$\\{}$[52.71,\,73.34]$\end{tabular} & \begin{tabular}{@{}c@{}}$-8.18$\\{}$[-14.40,\,-1.95]$\end{tabular}\\
\bottomrule\end{tabular}
\medskip
\end{table}
The state assessment did not identify a nonbaseline variant with both high formation and low task-aligned usage under the specified thresholds (Technical supplement S2).
\subsection{Decoded-reference and motion comparisons}
\paragraph{Motion decomposition and expanded context.}
The decoded-reference comparison uses four variants, twelve source checkpoints and six reference checkpoints. We report return and motion contrasts separately.
For one evaluation rollout, with planar velocity $v_t$, target unit direction $d_\alpha=(\cos\alpha,\sin\alpha)$, mean speed $s=H^{-1}\sum_t\|v_t\|$, and direction cosine $c=\sum_t v_t^\top d_\alpha/\sum_t\|v_t\|$, the directional return is $J=\sum_t v_t^\top d_\alpha=Hsc$, where $H=200$ and $dt=0.05$. The pinned Ant-Dir implementation returns only forward velocity projected onto the target direction; control and contact costs and the survival bonus are not included. Subscripts $a$ and $b$ denote the two compared conditions. Here $s$ and $c$ are rollout-level quantities, not separately averaged population summaries. We use the symmetric identity
\begin{align}
 \Delta J &= D_{\rm dir}+D_{\rm spd},\\
 D_{\rm dir}&=\frac{H}{2}(s_b+s_a)(c_b-c_a),\qquad
 D_{\rm spd}=\frac{H}{2}(c_b+c_a)(s_b-s_a).
\end{align}
The identity separates speed and directional contributions to return. Near-stationary paths have unavailable direction diagnostics, as specified in Technical supplement S2.

The expanded-context comparison supplies each baseline consumer with the mean of 128 separately encoded context episodes from the same development task (fixed sampling seed). These episodes exclude the twenty diagnostic contexts and all episodes containing the diagnostic action-query states. The fixed embedding is reused over the twenty reset seeds. The comparison changes both context volume and context composition.
\begin{table}[t]
\centering\small
\caption{Decoded-reference and expanded-context contrasts with recorded 95\% percentile intervals. Decoded-reference and direction-change intervals use three source and three reference seeds with 729 crossed draws; expanded-context intervals use three source seeds with 27 draws. Directional-contribution intervals are also positive for every variant.}
\begin{tabular}{lrrr}
\toprule
\textbf{\boldmath Variant} & \textbf{\boldmath Decoded-reference gain} & \textbf{\boldmath Direction change} & \textbf{\boldmath Expanded-context gain}\\
\midrule
FOCAL-style  & $26.74\;[12.62,\,44.44]$ & $0.131\;[0.100,\,0.169]$ & $4.90\;[1.90,\,7.84]$\\
UNICORN-style  & $27.94\;[16.90,\,44.08]$ & $0.110\;[0.072,\,0.153]$ & $-0.89\;[-4.04,\,3.28]$\\
End-to-end  & $22.99\;[8.01,\,37.16]$ & $0.099\;[0.067,\,0.135]$ & $6.56\;[3.34,\,9.90]$\\
Random  & $51.39\;[42.14,\,62.05]$ & $0.245\;[0.192,\,0.290]$ & $14.44\;[9.65,\,20.33]$\\
\bottomrule
\end{tabular}

\label{tab:meta-usage}
\end{table}

All four decoded-reference return intervals and direction-change intervals are positive. The 98.75\% return sensitivity intervals also remain positive. Source-to-decoded speed ratios lie outside the specified $[0.9,\,1.1]$ range: the directional improvements accompany speed changes.
Expanded-context gain divided by the mean reference gap is 0.183, $-0.032$, 0.285 and 0.281 in table order. These ratios summarize point estimates.
\subsection{Paired adaptation results}
\paragraph{Treatments and statistical units.}
All adaptations start from twelve complete 200,000-update states. T0 retains the native rule, T1 freezes the representation, and T3 permits critic gradients into the encoder/aggregator while retaining applicable auxiliary objectives; each runs 40,000 updates. T1$'$ freezes the representation, initializes a new actor, critics and matching targets, clears consumer Adam states and trains for 200,000 updates. Other continuations restore optimizer, RNG, sampler and normalization state. Sampling prefixes match within source, including the first 40,000 updates of T1$'$.

Random T1=T0 and end-to-end T3=T0 are shared runs. Cost comparisons use T0, T1 and T3 at 40,000 updates.
For consumer adaptation, let $g_t=J_t-J_{\rm ctx}$ and $d=J_{\rm decode}-J_{\rm ctx}$. Table~\ref{tab:meta-repair} reports the secondary half-gap contrast $g_t-d/2$. The specified joint recovery analysis additionally requires positive lower bounds for direction change and for the directional contribution minus half the return gain. None of the eight consumer alternatives meets this criterion; the conditional expansion to more sources or another environment was not run. Technical supplement S4 retains the full decision rule.
\begin{table}[htbp]\centering\small
\caption{All Ant adaptation gains and consumer half-gap contrasts. Brackets are the 95\% intervals. Gains resample sources; half-gap contrasts resample source and reference axes. Shading marks the two adaptation examples discussed in the main text; asterisks identify aliases. A dash denotes a contrast outside the consumer-only recovery definition.}
\label{tab:meta-repair}
\begin{tabular}{llrr}\toprule
\textbf{\boldmath Model family} & \textbf{\boldmath Procedure} & \textbf{\boldmath Return gain} & \textbf{\boldmath Half-gap contrast}\\
\midrule
FOCAL-style & T0 & $2.40\;[-1.32,\,6.37]$ & ---\\
 & T1 & $2.86\;[0.02,\,5.20]$ & $-10.51\;[-19.76,\,-3.44]$\\
 & T1$'$ & $12.11\;[5.73,\,20.02]$ & $-1.27\;[-8.42,\,6.73]$\\
 & T3 & $9.30\;[5.85,\,13.77]$ & ---\\
\addlinespace[3pt]
UNICORN-style & T0 & $1.83\;[-2.24,\,5.68]$ & ---\\
 & T1 & $3.61\;[0.42,\,7.32]$ & $-10.36\;[-18.49,\,-3.00]$\\
 & T1$'$ & $5.63\;[-4.03,\,13.40]$ & $-8.34\;[-22.60,\,4.13]$\\
 & T3 & $10.00\;[8.15,\,11.54]$ & ---\\
\addlinespace[3pt]
End-to-end & T0 & $11.60\;[0.27,\,23.40]$ & ---\\
 & T1 & $12.41\;[1.27,\,21.19]$ & $0.91\;[-12.21,\,13.45]$\\
\rowcolor{KeyRowTint}
 & T1$'$ & $21.71\;[10.14,\,31.62]$ & $10.21\;[-3.08,\,24.18]$\\
 & T3* & $11.60\;[0.27,\,23.40]$ & ---\\
\addlinespace[3pt]
Random & T0 & $2.04\;[-0.04,\,4.19]$ & ---\\
 & T1* & $2.04\;[-0.04,\,4.19]$ & $-23.65\;[-28.97,\,-17.73]$\\
 & T1$'$ & $-1.05\;[-2.65,\,0.18]$ & $-26.74\;[-31.98,\,-21.48]$\\
\rowcolor{KeyRowTint}
 & T3 & $46.25\;[36.17,\,55.68]$ & ---\\
\bottomrule\end{tabular}\end{table}

\paragraph{Encoder-adaptation contrasts.}
Allowing critic gradients into the random encoder produces a return gain of 46.25 $[36.17,\,55.68]$ and a descriptive T3-minus-T1 contrast of 44.21 $[34.83,\,52.02]$. Its direction change is 0.394 $[0.361,\,0.427]$, and its algebraic directional contribution is 41.34 $[35.43,\,47.89]$. Encoder adaptation produces a substantial improvement associated with directional motion. FOCAL-style and UNICORN-style also have positive descriptive T3-minus-T1 contrasts, 6.44 $[2.22,\,10.53]$ and 6.39 $[3.94,\,8.48]$; end-to-end T3 uses the same run as T0.
\paragraph{Uncertainty and continuation cost.}
Reference and half-gap contrasts cross the three source and three reference axes (729 ordered draws); source-only contrasts use 27 draws. Tasks and resets are fixed, and comparisons share the resampled indices. Technical supplement S4 records sensitivity intervals and timing definitions. Consumer-only continuation takes less allocated GPU time than T0 in the three nonrandom families, while its paired return differences span zero; the complete time and return contrasts are retained there.

\subsection{Function-preserving coordinate conditioning}\label{app:strength-ant}
To examine coordinate conditioning while preserving initial predictions, we apply regularized ZCA to three end-to-end sources with frozen encoders. Training embeddings define mean $\mu$ and covariance $C=Q\operatorname{diag}(c_i)Q^\top$, with
\begin{equation}
 M=Q\operatorname{diag}\bigl(\sqrt{c_i+\lambda}\bigr)Q^\top,\quad
 \lambda=0.01\operatorname{tr}(C)/41,\quad u=M^{-1}(z-\mu).
 \label{eq:ant-conditioning}
\end{equation}
Compensating each consumer input layer by $W_u=W_zM$ and $b'=b+W_z\mu$ gives $W_uu+b'=W_zz+b$ initially. Both conditioned and raw controls reset consumer Adam states and receive paired 40,000-update continuations; the raw control therefore differs from T1. Neither development outcomes nor task labels select the transform. Technical supplement S4 gives implementation checks and sampling details.

Table~\ref{tab:ant-conditioning} shows one positive and two negative source effects, with a mean of $-9.24$. The 95\% interval $[-26.41,\,7.78]$ uses 10,000 crossed source--task bootstrap draws over three sources and ten development tasks, holding twenty resets per task fixed. This coordinate change did not produce a reliable adaptation gain.

\begin{table}[!ht]
\centering
\small
\caption{Fixed-endpoint Ant conditioning comparison. Each entry averages ten development tasks and twenty resets. The paired mean contrast is $-9.24$, with a 95\% crossed source--task bootstrap interval of $[-26.41,\,7.78]$. Source seeds, not individual rollouts or the six treatment cells, are the model replications.}
\begin{tabular}{lrrr}
\toprule
\textbf{\boldmath Source seed} & \textbf{\boldmath Raw + Adam reset} & \textbf{\boldmath ZCA + Adam reset} & \textbf{\boldmath ZCA $-$ raw}\\
\midrule
0 & 71.59 & 79.84 & $+8.25$\\
1 & 94.74 & 77.86 & $-16.88$\\
2 & 78.46 & 59.36 & $-19.10$\\
\midrule
\rowcolor{KeyRowTint}
Mean & 81.60 & 72.35 & $-9.24$\\
\bottomrule
\end{tabular}

\label{tab:ant-conditioning}
\end{table}

\section{Additional procedure-selection results}
\label{app:selection}
\subsection{Feature-based procedure selection}
\paragraph{Treatment prediction and uncertainty.}
Outer validation leaves out a whole source trajectory: both
late checkpoints for the two ICL settings and one family-by-seed model for W1. Regularization is
selected by inner leave-one-source-group validation from
$\{10^{-3},10^{-2},10^{-1},1,10,10^2,10^3\}$, with an unpenalized intercept.
One ridge model predicts each treatment's $G$. The matched performance/reference
baseline and Baseline + diagnostics share $S_{\rm ctx}$, $S_{\rm noctx}$, $S_{\rm ref}$, $\rho$,
its missing indicator, progress, context fraction, and distribution-shift
indicator. Baseline + diagnostics additionally receives $\widetilde F$, $U_{\rm dep}$, $\delta$,
and their missing indicators; $U_{\rm corr}$ is a reported diagnostic, not an
input to this predictor. Rank calibration uses the fixed collection of
pre-intervention features, including held-out features, without outcomes:
this is transductive feature preprocessing.
Imputation and model fitting remain inside the training folds.

We report regret relative to the observed best treatment, a hit within 0.01
$G$, and task error in its native scale. The fixed-treatment baseline chooses
its treatment using training-fold mean $G$, not the held-out outcome. The
95\% intervals for predictor contrasts resample whole source trajectories
10,000 times, preserving checkpoint and method pairing. They are descriptive,
do not refit the predictor on each draw, and are not multiplicity-adjusted.

\paragraph{Source grouping and early-checkpoint analyses.}
These are within-setting development evaluations. Linear ICL, sinusoidal ICL and W1 have 15, 6 and 18 outer source folds, with 14, 5 and 17 training sources, respectively. Inner folds preserve source groups. Prediction ties choose T0, T1, T2 in order; the random policy uses a seeded uniform treatment permutation. Training-fold medians impute missing continuous features (0.5 for wholly missing columns), with indicators.

The step-700 linear-ICL extension followed earlier development outcomes and prior final-test exposure. It evaluates reconstructed checkpoints from the same fifteen source trajectories, with expanded rank calibration on 45 initial feature rows. Only development results are reported. Technical supplement S5 gives replay and switching details.

\begin{table}[!ht]\centering\small
\caption{Within-setting development prediction. Regrets are in $G$ units; all MSE columns display raw MSE multiplied by $10^6$ (native output units for ICL, raw coordinates for W1). There are 30/12/18 starts but 15/6/18 source groups. Paired regret intervals appear in Table~\ref{tab:selector-ci}. Shading pairs the baseline and its diagnostic augmentation. Diagnostics w/o $\delta$ omits the decoded-reference feature; RankMe and LogME are feature baselines.}
\setlength{\tabcolsep}{5pt}
\begin{tabular}{lrrrrrr}\toprule
\textbf{\boldmath Policy} & \textbf{\boldmath Linear regret} & \textbf{\boldmath Linear MSE} & \textbf{\boldmath Sine regret} & \textbf{\boldmath Sine MSE} & \textbf{\boldmath W1 regret} & \textbf{\boldmath W1 MSE}\\
\midrule
\rowcolor{KeyRowTint}
Baseline + diagnostics & 0.1229 & 37061.97 & 0.0698 & 989.52 & 0.0281 & 277.24\\
\rowcolor{KeyRowTint}
Performance/reference & 0.0666 & 36454.78 & 0.0071 & 908.06 & 0.0332 & 276.02\\
Current score & 0.0324 & 35734.91 & 0.0080 & 909.67 & 0.0449 & 277.36\\
Progress & 0.0324 & 35734.91 & 0.0071 & 908.06 & 0.0378 & 277.18\\
Fixed treatment & 0.0324 & 35734.91 & 0.2956 & 1236.96 & 0.0378 & 277.18\\
Probe only & 0.0324 & 35734.91 & 0.0740 & 997.71 & 0.0316 & 277.00\\
RankMe & 0.0324 & 35734.91 & 0.1687 & 1035.88 & 0.0269 & 276.77\\
LogME & 0.0324 & 35734.91 & 0.0173 & 927.46 & 0.0307 & 276.87\\
Diagnostics w/o $\delta$ & 0.0829 & 36735.62 & 0.0843 & 993.65 & 0.0390 & 277.62\\
Random & 0.2379 & 39338.24 & 0.2607 & 1079.70 & 0.0566 & 311.06\\
\bottomrule\end{tabular}
\label{tab:allpred}
\end{table}
\begin{table}[!ht]\centering\small
\caption{Added diagnostics minus performance/reference baseline: paired regret differences in setting-specific $G$ units. Positive values favor the baseline. Source-trajectory bootstrap intervals are descriptive and do not refit the selector.}
\label{app:selector-ci}\label{tab:selector-ci}
\begin{tabular}{lrr}\toprule
\textbf{\boldmath Setting} & \textbf{\boldmath Difference} & \textbf{\boldmath 95\% interval}\\
\midrule
Linear ICL & $0.0563$ & $[-0.1025,\,0.2714]$\\
Sinusoidal ICL & $0.0628$ & $[-0.0125,\,0.2008]$\\
W1 & $-0.0051$ & $[-0.0347,\,0.0194]$\\
\bottomrule\end{tabular}\end{table}
\subsection{Additional analyses of training responses}
\paragraph{Early-state results and information access.}
A policy fitted to other trajectories' late-checkpoint responses chose T1 for all fifteen early models, with regret 0.3271 versus 0.2941 for the performance/reference baseline. An expanded out-of-fold analysis could also use other trajectories' early responses; across 45 models, added diagnostics gave regret 0.0401 versus 0.0414, a difference of $-0.0013$ ($[-0.0040,\,0.0001]$). All three procedures improved every early model despite initial $\widetilde F$ of approximately 0.9824--0.9913.

\paragraph{Observed selection space in W1.}
Using the same eighteen models and equal model weights as Table~\ref{tab:allpred}, the mean observed best normalized gain is 0.2109655. The largest fixed-procedure mean is 0.1731158 (T2), giving a hindsight difference of 0.0378497. The exported per-model oracle values and fixed-procedure means suffice for this post-hoc calculation; \texttt{observed\_headroom.py} recomputes it without refitting. Observed maximization includes training and evaluation noise.

\paragraph{Relative performance versus absolute change.}
A post-hoc development comparison distinguishes finishing worse than another procedure from worsening relative to the initial model. At the fifteen final linear-ICL checkpoints, $E_{\rm T0}-E_{\rm T1}=4.907\times10^{-3}$ (95\% interval $[2.431,\,7.459]\times10^{-3}$), with twelve positive differences. In contrast, $E_{\rm T0}-E_{\rm before}=1.816\times10^{-3}$ ($[-0.590,\,4.111]\times10^{-3}$). Both corresponding intervals span zero in the fixed twelve-model W1 subset. Technical supplement S5 gives all contrasts, selected families and grouped resampling.

\paragraph{Four-frame treatment separation.}
\label{app:treatment-separation}
An analysis specified after aggregate outcomes, but before inspecting per-system errors, compares each model's observed best and second-best procedures. It uses 10,000 paired system draws and 98.333\% intervals for the three treatment pairs within each model. Four of eighteen models separate under this within-model correction, all favoring T2: cross-prediction seed 1 and all three mismatched-system seeds. Six separate with ordinary 95\% intervals. The conditional family-holdout extension was not run; Technical supplement S5 gives its qualification rule.

\subsection{Individualized selection in one-frame prediction}
\label{app:strength-q1}
The one-frame condition retains the donor history, future controls and horizon sixteen, with three seeds in each of native split, within-rollout and same-system. Three no-history, three known-drag and nine context readers use matched 10,000-update recipes and final checkpoints. On 75 diagnostic systems, knowing drag lowers MSE from $6.907\times10^{-3}$ to $5.293\times10^{-6}$. The paired difference is $6.902\times10^{-3}$ (95\% interval $[5.327,\,8.710]\times10^{-3}$), using reader-seed and system resampling. This satisfied the information-value criterion before continuation outcomes were observed.

Each source receives one T0/T1/T2 continuation with inherited one-frame reader moments, paired samples and the budgets in Appendix~\ref{app:training}. Evaluation uses 75 disjoint effect systems, with 32 windows each. A fixed hash partitions systems into folds of 38 and 37. Each fold selects a procedure per model or one fixed procedure minimizing mean error across models; the opposite fold scores the choices. Ties favor T0, T1 and T2 in order; held-out scores weight systems equally. The 10,000-draw bootstrap resamples sources within family and paired systems within folds, reselecting both policies in each draw. Intervals condition on one continuation per model--procedure pair.

\begin{table}[!htbp]
\centering
\small
\caption{One-frame W1 responses: descriptive raw coordinate MSE multiplied by
$10^6$, averaged over three source seeds per family. Each treatment has one
continuation repeat per source. Cross-fitted selection evaluates whether these response differences support individualized choices.}
\begin{tabular}{lrrrr}\toprule
\textbf{\boldmath Source family} & \textbf{\boldmath Before continuation} & \textbf{\boldmath T0} & \textbf{\boldmath T1} & \textbf{\boldmath T2}\\
\midrule
Split & 168.04 & 170.02 & 164.39 & 168.48\\
Within & 5554.40 & 5539.91 & 5530.50 & 5462.82\\
Same & 39.05 & 43.88 & 37.75 & 38.79\\
\bottomrule\end{tabular}

\label{tab:strength-q1}
\end{table}

The fixed choice is T2 in both folds: held-out MSE is $1890.03\times10^{-6}$ versus $1895.08\times10^{-6}$ for individualized choice. The raw benefit is $-5.05\times10^{-6}$ ($[-25.31,\,17.05]\times10^{-6}$). A separate 27-contrast, family-corrected analysis finds three positive T0 comparisons but no model with a reliable winner over both alternatives. The conditional selection extension was not run. Technical supplement S5 preserves its prespecified thresholds and the qualifying pairwise contrasts.

\paragraph{Sensitivity to the error scale.}\label{app:relative-selection}
Initial family errors differ substantially (Table~\ref{tab:strength-q1}). The post-hoc relative analysis uses the same arrays and folds, dividing each model's mean post-treatment error by its initial mean within the same fold:
\begin{equation}
 R_{i,t,\mathcal F}=\frac{|\mathcal F|^{-1}\sum_{s\in\mathcal F}E_{i,t,s}^{\rm after}}
 {|\mathcal F|^{-1}\sum_{s\in\mathcal F}E_{i,s}^{\rm before}}.
 \label{eq:relative-error}
\end{equation}
Selection and evaluation use their own denominators. The bootstrap recomputes denominators and reselects both policies on each draw. Table~\ref{tab:relative-selection} reports both objectives: fixed T2 under raw MSE becomes fixed T1 under relative error, with no established individualized advantage under either objective.

\begin{table}[!htbp]\centering\small
\caption{Cross-fitted choice under two aggregation objectives. Benefit is $(Q_{\rm fixed}-Q_{\rm per\mbox{-}start})/Q_{\rm fixed}$ where $Q$ is the held-out objective named in each row. The raw-MSE row is the specified analysis; the relative-error row is a post-hoc sensitivity analysis with the same resampling design. Raw MSE is multiplied by $10^6$; relative error is dimensionless.}
\label{tab:relative-selection}
\begin{tabular}{llrrl}\toprule
\textbf{\boldmath Objective} & \textbf{\boldmath Fixed choice} & \textbf{\boldmath Fixed error} & \textbf{\boldmath Per-model error} & \textbf{\boldmath Benefit (\%) [95\% CI]}\\
\midrule
\rowcolor{KeyRowTint}
Raw MSE ($\times10^6$) & T2 / T2 & 1890.03 & 1895.08 & $-0.27\;[-1.31,\,0.91]$\\
Relative error & T1 / T1 & 0.9799 & 0.9893 & $-0.96\;[-8.10,\,3.37]$\\
\bottomrule\end{tabular}\end{table}

\paragraph{Supporting weighting study.}\label{app:weighting}
Technical supplement S6 reports static reference-value weighting, including its training protocol, weight distributions and all task-error contrasts.

\section{Experimental materials}
\label{app:evidence}
The \href{https://dual-adaptation-review.mintyeft32768.chatgpt.site/}{code and numerical materials page} provides the same archive as the supplementary ZIP, containing numerical exports, analysis scripts and configuration records. Its \texttt{README.txt} gives CPU setup and figure-regeneration commands. The accompanying \emph{Technical supplement} preserves detailed training and diagnostic recipes (S1--S3), control and selection protocols (S4--S5), and the full static-weighting study (S6). All twenty natural-source and fifteen configuration-study source reports, paired per-system errors and aggregation scripts support recomputation of source--system bootstrap estimates. One-frame materials include errors, folds and code for raw-MSE and post-hoc relative-error analyses. Other exports cover the physical-prediction, ICL and control results. Configurations list sampling seeds, software revisions and implementation-name mappings; records distinguish source seeds, continuation repeats and evaluation units.

Complete training datasets, checkpoints and logs for the three-seed studies are unavailable. Natural-source and configuration-study training archives are maintained separately and excluded from this ZIP.

\end{document}